%% file: main.tex
\documentclass[letterpaper]{article} %
\usepackage[preprint]{aaai2027}  %
\usepackage[hyphens]{url}  %
\usepackage{graphicx} %
\usepackage{natbib}  %
\usepackage{caption} %
\usepackage{algorithm}
\usepackage{algorithmic}

\usepackage{newfloat}
\usepackage{listings}
\DeclareCaptionStyle{ruled}{labelfont=normalfont,labelsep=colon,strut=off} %
\floatstyle{ruled}
\newfloat{listing}{tb}{lst}{}
\floatname{listing}{Listing}

\usepackage{booktabs}

\usepackage{amsmath}
\usepackage{amssymb}
\usepackage{pgf}

\usepackage{xcolor}
\usepackage{makecell}

\title{DART: $\underline{\textbf{D}}$iffusion and $\underline{\textbf{A}}$uto$\underline{\textbf{R}}$egressive Modeling for $\underline{\textbf{T}}$race Reconstruction\\ in DNA Data Storage}
\author{
    Puru Sharma\thanks{Joint first authors.}\thanks{correspondence to: puru@u.nus.edu},
    Care Greene Lee\textsuperscript{\ensuremath{\ast}},
    Zhenhao Gu,\\
    Quinn Chua,
    Hugo Maximus Lim,
    Weng-Fai Wong
}
\affiliations{
    Department of Computer Science, National University of Singapore
}

\begin{document}

\maketitle

\begin{abstract}
Trace reconstruction is a central challenge in DNA data storage, where the original DNA strand is recovered from multiple noisy reads affected by insertions, deletions, and substitutions. Existing methods often rely on restrictive error models, sequential decoding, or locally defined consensus operations, limiting their ability to reconstruct sequences under complex and heterogeneous noise. In this work, we introduce DART, a diffusion and autoregressive framework for DNA trace reconstruction. Our approach represents reconstruction as the reversal of a discrete corruption process conditioned on an unordered set of noisy reads. A diffusion-based component iteratively constructs a global consensus representation, while an autoregressive refinement module models local dependencies and resolves remaining sequence ambiguities. This combination enables the model to jointly exploit evidence across reads while preserving dependencies along the reconstructed strand. We evaluate DART on synthetic sequencing channels and real DNA storage datasets across a range of read coverages and error rates. The results show that DART consistently achieves lower reconstruction error than existing alignment-based and deep-learning baselines, with particularly strong improvements under low-coverage and high-error conditions. These findings demonstrate that combining discrete diffusion with autoregressive refinement provides an effective and robust approach to trace reconstruction for DNA data storage.
\end{abstract}

\input{tex/intro}

\input{tex/background}

\input{tex/method}

\input{tex/eval}

\input{tex/discussion}

\input{tex/conclusion}
\bibliography{aaai2027}

\clearpage

\input{tex/supplementary}

\end{document}

%% file: tex/intro.tex
\section{Introduction}

The explosive growth of digital data has created an urgent need for storage technologies that can sustain long-term archival demands at a massive scale. Conventional media, such as magnetic and solid-state storage, face fundamental limits in density and durability~\cite{gantz2012digital}. DNA has emerged as a compelling alternative due to its extraordinary information density, long-term stability, and minimal energy requirements for archival storage~\cite{church:next,heckel:fundamental}. Rapid advances in DNA synthesis and high-throughput sequencing have further accelerated progress toward practical DNA-based storage systems~\cite{ceze:molecular}.

In a typical DNA data storage pipeline, digital information is encoded into synthetic DNA strands, which are synthesized, stored, and later sequenced for retrieval. Synthesis and sequencing introduce insertion, deletion, and substitution errors, yielding multiple noisy copies of each strand. Recovering the original strand from its corrupted reads, commonly referred to as \emph{trace or consensus reconstruction}, is therefore a fundamental computational challenge. The reliability of this reconstruction step directly impacts the overall fidelity of a DNA data storage system~\cite{organick2018random}.

A broad range of methods has been explored for this reconstruction task. Classical approaches rely on sequence alignment, dynamic programming, probabilistic inference, or consensus heuristics to infer the most likely original strand from a set of noisy reads. While effective under moderate noise, these methods often rely on handcrafted assumptions and may struggle to generalize across sequencing platforms and error profiles~\cite{gu2025efficient}. More recently, deep learning methods have been proposed to learn reconstruction directly from data, improving flexibility and performance. However, existing learning-based approaches typically treat the problem either as one-shot sequence prediction or strictly sequential decoding~\cite{treconlm}.

We posit that the optimal order to generate the reconstructed trace is not necessarily one-shot or left-to-right. Instead, trace reconstruction benefits from a bidirectional and iterative approach where bases with high evidence are anchored first, providing vital local context for neighboring positions. This perspective suggests modeling reconstruction not as a one-shot prediction problem, but as learning to reverse a corruption process, progressively denoising towards the underlying sequence while leveraging information across multiple noisy reads. This novel formulation provides a principled way to capture complex, data-driven error patterns. 

Motivated by this insight, we propose DART, to our knowledge, the first diffusion-based framework for DNA trace reconstruction. DART couples a discrete diffusion process that iteratively refines a consensus sequence with a lightweight autoregressive component that preserves local sequential patterns. The model employs an efficient encoder that aggregates information across multiple noisy reads, enabling scalable reconstruction from large sequencing clusters. By integrating iterative denoising with autoregressive sequence modeling, DART achieves both high reconstruction accuracy and efficient inference, making it suitable for practical DNA data storage pipelines.

We evaluate DART on both synthetic and real DNA data storage datasets. Compared with state-of-the-art classical and learning-based reconstruction methods, DART achieves consistent improvements in exact reconstruction accuracy and edit distance, and does so while remaining computationally efficient. Notably, despite being trained on low coverage clusters of 2 to 10 reads, DART generalizes well to much larger clusters, maintaining strong performance on clusters containing up to 185 reads. These results demonstrate the potential of diffusion-based sequence modeling as a robust and scalable framework for DNA trace reconstruction.

%% file: tex/background.tex
\section{Background}
\label{sec:background}

\subsection{DNA Storage Pipeline}

DNA data storage encodes digital information into synthetic DNA strands, of which many copies are synthesized and stored. To retrieve the stored data, the DNA pool is sequenced, generating multiple reads for each original strand. Sequencing introduces substitutions, insertions, and deletions, producing noisy rather than identical copies. Since sequencing yields a mixed pool of noisy reads from all strands, the reads must be partitioned into clusters so each cluster contains reads originating from the same original DNA strand. Trace reconstruction, also called consensus reconstruction, then recovers the original strand by integrating information across the noisy reads within each cluster~\cite{organick2018random}. The accuracy of this step is critical, since errors propagate to the final decoded data~\cite{sharma2024dna}.

\subsection{Trace Reconstruction Problem}
\label{subsec:problem}

Let $\Sigma = \{\mathtt{A}, \mathtt{C}, \mathtt{G}, \mathtt{T}\}$ denote the nucleotide alphabet. We consider an original DNA strand $x \in \Sigma^{L}$, where $L$ is the known length of the strand. After passing through the physical DNA storage channel, the strand is observed through $N$ variable-length noisy reads. We represent the corresponding read cluster as $C = (r_1, r_2, \ldots, r_N) \in (\Sigma^{\ast})^{N}$, where each read ($r_i \in \Sigma^{\ast}$) is a corrupted observation of the same underlying strand $x$. The lengths of the reads may differ from $L$ because of insertions and deletions during the sequencing and DNA storage process.

A trace reconstruction algorithm seeks to infer the original strand from the reads in $C$. Formally, it implements a mapping $f : (\Sigma^{\ast})^{N} \rightarrow \Sigma^{L}$, such that $\hat{x} = f(C)$ is an estimate of the unknown reference strand $x$. Reconstruction is performed independently for each cluster produced by the preceding clustering stage. During inference, the algorithm is given only the noisy reads and the expected strand length $L$. Its objective is to combine the information distributed across the $N$ reads and produce an estimate $\hat{x}$ that closely matches $x$.

Reconstruction quality is commonly measured using the Levenshtein distance, also referred to as the edit distance~\cite{Levenshtein1965BinaryCC}. It measures the minimum number of insertions, deletions, and substitutions required to transform $\hat{x}$ into $x$. The reconstruction objective can therefore be written as
\[
\min_f \; d_{\mathrm{edit}}\bigl(x,f(C)\bigr).
\]
An exact reconstruction is achieved when $\hat{x} = x$, or equivalently when $d_{\mathrm{edit}}(x, \hat{x}) = 0$.

\subsection{Prior Approaches}

\subsubsection{Conventional Methods}
Traditional strategies to infer the consensus sequence typically use multiple sequence alignment (MSA) algorithms~\cite{antkowiak2020low,edgar2004muscle}, read error correction~\cite{batu2004reconstructing,gopalan2018trace,lin2022managing,organick2018random,srinivasavaradhan2021trellis}, or de Bruijn graph construction~\cite{song2022robust,sabary2024reconstruction,gu2025efficient}. These methods often have theoretical guarantees under specific channel or error-model assumptions. However, MSA-based and error-correction methods can depend strongly on assumptions about the sequencing error process, and may become computationally expensive as cluster size increases~\cite{gu2025efficient}. Graph-based methods can also deteriorate at extremely high error rates~\cite{kamath2017hinge}, a regime relevant to long-term DNA storage~\cite{song2022robust}.

\subsubsection{Deep learning methods}
Recently, deep learning methods have shifted trace reconstruction from hand-designed error models toward data-driven sequence modeling. Early approaches including SRR~\cite{srr}, RobuSeqNet~\cite{robuseqnet}, DNAformer~\cite{dnaformer}, DNA-GAN~\cite{dna_gan}, and DNARetrace~\cite{dnaretrace}, explored transformer, convolutional, generative, and graph-based architectures to learn consensus reconstruction directly from noisy reads. More recently, TReconLM~\cite{treconlm} showed that autoregressive transformer models can achieve state-of-the-art reconstruction accuracy by casting the task as sequence generation. However, autoregressive decoding is inherently sequential, which prevents revising earlier predictions and incurs substantial computational and memory cost during inference. These limitations motivate alternative generative formulations that enable iterative refinement of predictions while maintaining efficient decoding.

%% file: tex/method.tex
\section{Methodology}
\label{sec:methodology}

\begin{figure*}[t]
    \centering
    \includegraphics[width=0.95\linewidth]{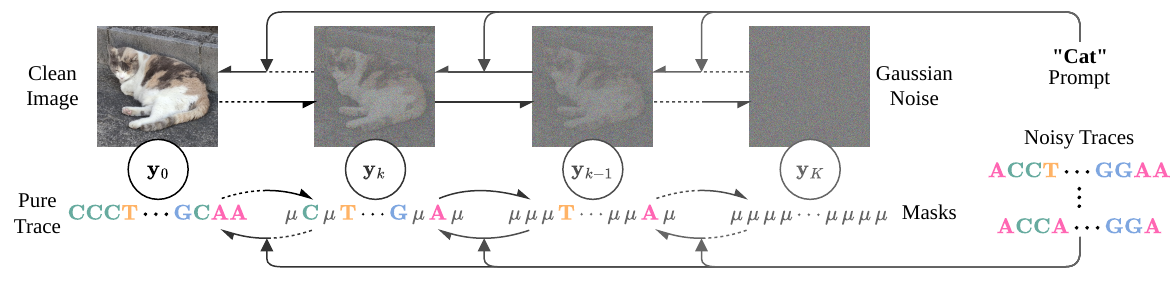}
    \caption{Continuous Gaussian diffusion for images versus absorbing-mask diffusion on a discrete DNA canvas.}
    \label{fig:diffusion}
\end{figure*}

Motivated by the limitations discussed above, we design DART around three principles. First, the model should aggregate an unordered set of variable-length reads without requiring a fixed alignment or a predetermined error model. Second, global reconstruction should be bidirectional and iterative, allowing uncertain positions to be reconsidered using evidence from the complete read cluster. Third, the architecture should remain computationally efficient as the number and length of the reads increase. DART realizes these principles by combining an axial read encoder, a discrete diffusion planner, and a lightweight autoregressive decoder.

\subsection{Overview and Design Rationale}
\label{subsec:method_overview}

Diffusion models provide a natural mechanism for iterative reconstruction. Rather than generating the complete output from left to right, they recover a structured sample through a sequence of denoising decisions. At each step, uncertain predictions can be reconsidered using the partially reconstructed output and the available conditioning information. This property is particularly suitable for trace reconstruction, where evidence for each reference nucleotide is distributed across multiple corrupted reads.

However, a direct application of conventional diffusion models to DNA read clusters is problematic. Standard image diffusion assumes a fixed-dimensional continuous representation and defines its forward process through the gradual addition of Gaussian noise. A DNA read cluster instead consists of an unordered set of discrete, variable-length sequences affected by insertions, deletions, and substitutions. Applying diffusion directly to the reads would therefore require them to be aligned to a common coordinate system. It would also incorrectly equate the artificial diffusion process used for learning with the physical corruption process that produced the sequencing reads.

DART avoids this mismatch by separating the observed corruption from the model's denoising process. The noisy reads are treated as fixed conditioning evidence, while an absorbing-mask discrete diffusion process is applied to a separate, fixed-length \emph{consensus canvas} representing the unknown reference strand. The canvas is initialized with mask tokens and refined over a small number of bidirectional decoding steps. Because every canvas position is predicted in parallel, the model can use both left and right context and reconsider uncertain decisions across iterations.

\begin{figure*}[t]
    \centering
    \includegraphics[width=0.95\linewidth]{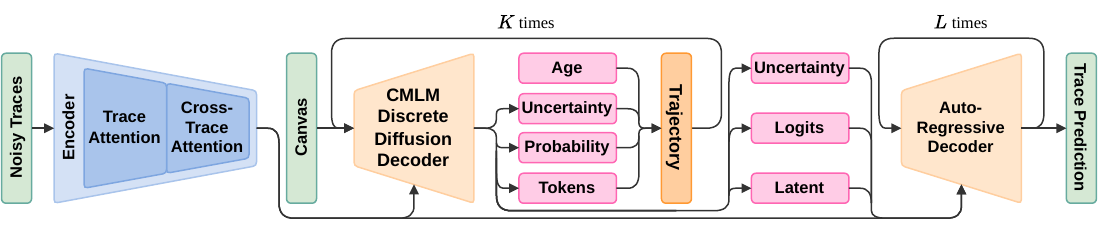}
    \caption{DART's architecture. Please refer to the Supplementary material for detailed architecture and implementation details.}
    \label{figure:architecture}
\end{figure*}

As illustrated in Figure~\ref{figure:architecture}, DART contains three principal components. An axial read encoder first aggregates information within individual reads and across the read cluster. A bidirectional diffusion planner then cross-attends to this encoded memory and iteratively constructs a global consensus canvas. Finally, a lightweight autoregressive decoder conditions on both the global plan and the encoded read memory to preserve local sequential dependencies in the final reconstruction. This division of labor combines the global and revisable reasoning of discrete diffusion with the local modeling strength of autoregressive generation.

Drawing on conditional masked language modeling~\cite{cmlm}, discrete diffusion language models~\cite{austin2021structured,sahoo2024simple,diffusiongemma}, and hybrid diffusion-autoregressive generation~\cite{latent_darm}, DART adapts these ideas to the distinctive structure of trace reconstruction.

DNA data storage is a fixed-length setting, and therefore the expected target length \(L\) is known at inference time. Given a read cluster \(C=(r_1,\ldots,r_N)\), DART models the conditional reconstruction distribution \(p(x\mid C,L)\).
The axial encoder first maps the noisy reads to a contextual memory \(M_{\mathrm{encoder}}\). Denoting \(\mathtt{[MASK]}\) as \(\mu\), the diffusion planner then initializes a fixed-length canvas $y^{(0)} = \bigl(\mu, \ldots, \mu \bigr)$ and refines it over \(K\) iterations, producing \(y^{(1)},\ldots,y^{(K)}\). The resulting planner representations are used to construct a latent sequence plan. Finally, the lightweight autoregressive decoder conditions on this plan and the encoded reads to produce the reconstructed strand \(\hat{x}\).

\subsection{Axial Read Encoder}
\label{subsec:axial_encoder}

The input cluster is padded to a common read length
\(L_{\mathrm{read}}\) and embedded into
\[
H^{(0)}
\in
\mathbb{R}^{N \times L_{\mathrm{read}} \times d},
\]
where \(d\) is the hidden dimension. Padding positions are excluded using an attention mask. Positional information within each read is represented using rotary positional embeddings (RoPE)~\cite{su2024roformer}.

A naive transformer over all read tokens would apply self-attention to the flattened cluster and incur quadratic complexity $\mathcal{O}\left(N^2L_{\mathrm{read}}^2\right)$.
This becomes expensive when either the sequencing depth or read length is large. We instead factorize attention along the two axes of the input.

Each axial encoder layer first performs sequence-level self-attention independently within every read. This operation captures local and long-range dependencies along each noisy sequence and has complexity $\mathcal{O}\left(NL_{\mathrm{read}}^2\right)$.
The representation is then transposed along the read and sequence axes, after which cross-read self-attention aggregates evidence across the \(N\) traces. This operation has complexity $\mathcal{O}\left(L_{\mathrm{read}}N^2\right)$.
The resulting attention complexity is therefore
\[
\mathcal{O}\left(
NL_{\mathrm{read}}^2
+
L_{\mathrm{read}}N^2
\right).
\]

We do not assign positional embeddings to the read index. Consequently, the cross-read operation is permutation equivariant and does not depend on the arbitrary order in which reads are presented. After the final encoder layer, the representations are flattened into an encoder memory
\[
M_{\mathrm{encoder}}
\in
\mathbb{R}^{(NL_{\mathrm{read}})\times d},
\]
which is reused by both the diffusion planner and the autoregressive decoder.

\subsection{Discrete Diffusion Planner}
\label{subsec:diffusion_planner}

\subsubsection{Absorbing-Mask Corruption}
\label{subsubsec:mask_corruption}

DART formulates consensus reconstruction as an absorbing-mask discrete diffusion process on the fixed-length reference canvas. Let $\mu$ denote the absorbing mask state and $\alpha_t$ the corruption level. The forward marginal for each reference position is
\[
q(y_t^i \mid x_i)
=
(1-\alpha_t)\delta_{x_i}(y_t^i)
+
\alpha_t\delta_{\mu}(y_t^i).
\]
Rather than explicitly unrolling the forward Markov chain, we directly sample its marginal corruption level, using $\alpha_t=1$ with probability $0.35$ and otherwise $\alpha_t\sim\mathcal{U}(0.15,0.85)$. Each position is independently masked according to $\alpha_t$, and the planner is trained in an $x_0$-prediction parameterization to recover the ground-truth nucleotide at every valid position. To improve robustness to imperfect intermediate states, each visible base is additionally corrupted with probability $0.02$. Thus, the planner must verify visible predictions against the read cluster rather than simply copying the current canvas.

\subsubsection{Bidirectional Canvas Refinement}
\label{subsubsec:canvas_refinement}

Given the canvas from the previous iteration \(y^{(k-1)}\), the bidirectional decoder performs self-attention over the complete target sequence, cross-attends to the encoder, and references the trajectory context \(z^{(k-1)}\). It predicts a distribution over the nucleotide alphabet at every position:
\[
P_{i,\alpha}^{(k)}
=
p_{\theta}
\left(
x_i=\alpha
\mid
y^{(k-1)},M_{\mathrm{encoder}},z^{(k-1)}
\right),
~~%
\alpha\in\Sigma.
\]
The predicted nucleotide and its confidence are
\[
\hat{x}_i^{(k)}
=
\operatorname{argmax}_{\alpha\in\Sigma}P_{i,\alpha}^{(k)}
~~~and~~~
c_i^{(k)}
=
\max_{\alpha\in\Sigma}P_{i,\alpha}^{(k)},
\]
respectively. We define the corresponding uncertainty as
\[
u_i^{(k)}
=
1-c_i^{(k)}.
\]

At every refinement step, the decoder repredicts the complete canvas. Let \(m_k\) denote the number of positions retained after iteration \(k\), where
\[
m_k =
\left\lceil
\frac{k}{K} L
\right\rceil,
\qquad
k=1,\ldots,K.
\]
The retained positions are selected according to confidence:
\[
\mathcal{M}_k
=
\operatorname{argtop}_{m_k}
\left(
c_1^{(k)},\ldots,c_L^{(k)}
\right).
\]
The canvas supplied to the following iteration is
\[
y_i^{(k)}
=
\begin{cases}
\hat{x}_i^{(k)},
& i\in \mathcal{M}_k, \\[1mm]
\mu,
& i\notin \mathcal{M}_k.
\end{cases}
\]

Thus, high-confidence predictions provide context for the next iteration, while the remaining positions are remasked and reconsidered. Because the model repredicts the complete canvas and recomputes its confidence ranking at every step, previously retained positions may also be replaced when their predictions are no longer among the most confident. After the final iteration, all \(L\) positions are retained.

\subsubsection{Trajectory Conditioning}
\label{subsubsec:trajectory}

Successive denoising predictions are not treated as independent. The trajectory module stores the predicted token, predicted nucleotide distribution, and uncertainty from recent refinement states. For a previous refinement state \(t\), the per-position trajectory feature is
\[
h^{(t)}_i
=
e_{\mathrm{token}}\!\left(\hat{x}^{(t)}_i\right)
+
\sum_{\alpha\in\Sigma}P^{(t)}_{i,\alpha}e_{\mathrm{token}}(\alpha)
+
W_u u^{(t)}_i
+
e_{\mathrm{age}}(t),
\]
where $e_{token}$ denotes the learned token embedding function, $W_u$ is a linear projection for the scalar uncertainty, and $e_{age}$ is an age embedding that encodes the relative recency of the past refinement state $t$.

DART averages the most recent trajectory features,
\[
\bar{h}_i
=
\frac{1}{|\mathcal{T}|}
\sum_{t\in \mathcal{T}}h^{(t)}_i,
\qquad |\mathcal{T}|\le 4,
\]
and gates the resulting trajectory context before adding it to the next canvas embedding:
\[
z_i
=
\bar{h}_i
\odot
\sigma
\left(
\operatorname{MLP}
\left(
\operatorname{RMSNorm}(\bar{h}_i)
\right)
\right).
\]
This communicates both the previous discrete canvas and the planner's uncertainty over alternative bases.

The same \(D\)-layer decoder is applied at each of the \(K\) refinement steps, yielding \(KD\) decoder-block evaluations while sharing parameters across iterations. The number of iterations can be varied at inference time to trade computation for reconstruction quality.

\subsection{Lightweight Autoregressive Decoder}
\label{subsec:ar_decoder}

Parallel canvas prediction provides global bidirectional context, but it does not explicitly factorize the joint distribution of neighboring nucleotides. Predicting all positions simultaneously can therefore underrepresent fine-grained local dependencies. DART addresses this limitation using a lightweight autoregressive decoder inspired by Latent-DARM~\cite{latent_darm}.

\subsubsection{Latent Plan Construction}
\label{subsubsec:latent_plan}

The autoregressive decoder receives both the raw encoder memory and the final planner state. Let \(H_{\mathrm{plan}}\) denote the planner hidden states,
\(S_{\mathrm{plan}}\) the planner nucleotide logits, and \(u_{\mathrm{plan}}\)
the planner uncertainty. The AR memory is
\[
Z_{\mathrm{AR}}
=
\operatorname{concat}
\left(
H_{\mathrm{plan}},
\Pi_S(S_{\mathrm{plan}}),
\Pi_u(u_{\mathrm{plan}}),
M_{\mathrm{encoder}}
\right),
\]
where \(\Pi_S\) and \(\Pi_u\) are learned projections. Thus the AR head can attend
to the encoded reads, the planner hidden states, the planner logits, and the
planner uncertainty.

During AR training, the latent plan is sampled from a mixture of masked, confidence-selected, and Halton-spaced planner states. The schedule is sampled uniformly from \(\{\mathtt{mask},\mathtt{entropy},\mathtt{halton}\}\). For non-mask schedules, the planner is run for \(s\in\{1,2,4,8\}\) refinement steps before constructing the AR memory.

Training with this mixture prevents the autoregressive decoder from depending on a single plan density or selection strategy. It also exposes the decoder to plans of varying quality, ranging from weakly specified canvases to plans containing reliable global anchors.

During AR inference, the default latent plan uses Halton-spaced commits from the diffusion planner. The selected predictions serve as discrete anchors distributed throughout the target, while the projected hidden states, logits, and uncertainties preserve richer planner information for all positions.

\subsubsection{Causal Sequence Decoding}
\label{subsubsec:causal_decoder}

The autoregressive decoder generates the final sequence from left to right:
\[
p_{\phi}(x\mid C,Z_{\mathrm{AR}})
=
\prod_{i=1}^{L}
p_{\phi}
\left(
x_i
\mid
x_{<i},Z_{\mathrm{AR}}
\right).
\]
Causal self-attention models dependencies among previously generated target tokens, while cross-attention retrieves evidence from both the encoded read cluster and the diffusion-derived latent plan.

The division of labor between the two decoders is intentional. The bidirectional planner performs global reconstruction in parallel, identifies reliable sequence anchors, and estimates uncertainty across the complete target. The smaller autoregressive decoder then enforces local consistency around those anchors. DART therefore retains the local sequence-modeling capability of autoregressive generation without assigning all global reconstruction work to a large sequential decoder.

\begin{figure*}[t]
    \centering
    \resizebox{\textwidth}{!}{
        \input{figures/plot.pgf}
    }
    \caption{DART reconstruction performance on \textbf{(a)} simulated DNA storage~\cite{treconlm}  \textbf{(b)} real Microsoft~\cite{srinivasavaradhan2021trellis}, and   \textbf{(c)} real Chandak~\cite{chandak} datasets across sequencing coverages.}
    \label{fig:l110}
\end{figure*}

\subsection{Training Objectives}
\label{subsec:training_objectives}

Let \(\mathcal{V}\) denote the set of valid supervised target positions. Because the planner is required to verify visible tokens as well as recover masked or corrupted tokens, its reconstruction loss is evaluated over all positions in \(\mathcal{V}\):
\[
\mathcal{L}_{\mathrm{plan}}
=
-
\frac{1}{|\mathcal{V}|}
\sum_{i\in\mathcal{V}}
\log
p_{\theta}
\left(
x_i
\mid
y,M_\mathrm{encoder}
\right).
\]

To expose the planner to its own intermediate outputs, \(65\%\) of training batches use trajectory refinement. For such a batch, the model performs $s\in\{1,2,4\}$
refinement iterations without gradient computation before evaluating the loss on the final iteration. At most the four most recent iterations are retained in the trajectory context. This reduces the discrepancy between training on artificially corrupted reference canvases and inference from the model's own intermediate predictions.

The autoregressive decoder is trained with teacher forcing. Its token-level cross-entropy is weighted by the planner confidence. Let \(c_i\) denote the planner confidence at position \(i\), and let \(\lambda=0.20\) be a floor weight.
We use
\[
w_i
=
\lambda
+
(1-\lambda)c_i.
\]
The AR objective is
\[
\mathcal{L}_{\mathrm{AR}}
=
-
\frac{
\sum_{i\in\mathcal{V}}
w_i
\log p_\phi(x_i\mid x_{<i},Z_{\mathrm{AR}})
}{
\sum_{i\in\mathcal{V}}w_i
}.
\]
This weighting encourages the AR decoder to preserve high-confidence global anchors from the planner while still assigning a nonzero loss to uncertain positions through the floor $\lambda$.

DART uses four-phase staged training, alternating planner and AR optimization while freezing the other component to limit unstable co-adaptation between the global planner and the causal decoder, and allows each component to learn its intended role before later refinement. Full phase schedules, hyperparameters, and loss weights are provided in the Supplementary.

\subsection{Inference and Computational Properties}
\label{subsec:method_inference}

At inference time, the read cluster is encoded once to obtain the fixed encoder memory \(M_\mathrm{encoder}\). The target canvas is initialized as $y^{(0)} = \left( \mu, \ldots, \mu \right)$.
The bidirectional planner then performs \(K\) refinement iterations. At each iteration, it predicts all nucleotide positions in parallel, updates the trajectory representation, retains the most confident positions according to the refinement schedule, and remasks the remaining positions for the next iteration.

After the final planning step, the planner outputs are converted into latent memory \(Z_{\mathrm{AR}}\). The default inference plan retains CMLM predictions at Halton-spaced target positions, providing distributed sequence anchors before the autoregressive decoder generates the final strand from left to right.

The axial encoder avoids full attention over the Cartesian product of reads and sequence positions, reducing its attention complexity from
\[
\mathcal{O}\left(N^2L_{\mathrm{read}}^2\right)
~~to~~ 
\mathcal{O}\left(
NL_{\mathrm{read}}^2
+
L_{\mathrm{read}}N^2
\right).
\]
The encoded read representation is computed once and reused throughout planning and autoregressive decoding. Unlike a decoder-only architecture that places read tokens and generated target tokens into a single causal sequence, DART stores the reads separately as fixed cross-attention memory. Consequently, the causal self-attention KV cache of the autoregressive head scales with the generated target prefix rather than with the concatenated source-and-target sequence. The cross-attention memory remains fixed and does not grow as target tokens are generated.

Because the large bidirectional planner predicts target positions in parallel and only the lightweight autoregressive head performs sequential generation, DART reduces the causal decoding workload and KV-cache footprint relative to a fully decoder-only reconstruction architecture such as TReconLM~\cite{treconlm}.

%% file: tex/eval.tex
\section{Evaluations}

We evaluate DART on both synthetic and real-world DNA storage datasets, comparing against representative deep learning and traditional trace reconstruction methods. We report the mean Levenshtein edit distance between reconstructed strand and ground truth, and the failure rate, defined as the percentage of incorrectly reconstructed strands. Failure rate is plotted against cluster size to assess performance across sequencing coverages. Following the state-of-the-art~\cite{treconlm}, we train separate DART models for sequence lengths 60, 110, and 180, and a variable length model for lengths from 1 to 200, using synthetic IDS-generated data with cluster sizes sampled uniformly between 2 and 10 reads. For real data, we evaluate on Microsoft L110 and Chandak L117, with Noisy-DNA L60, all edit distance results, and additional coverage settings reported in the supplementary.

We compare against the state-of-the-art deep learning method TReconLM~\cite{treconlm} and representative traditional baselines, including BBS~\cite{gu2025efficient}, CPL~\cite{dnaformer}, iterative reconstruction~\cite{sabary2024reconstruction}, and NWA~\cite{sharma2024dna}. These are the best methods available in their respective papers. For brevity, results for additional methods that performed worse are reported in the supplementary material~\cite{edgar2004muscle,dnaformer,sharma2024dna}. We use the authors' implementations, tuning deep learning methods on the validation set when possible and using recommended settings for traditional methods. All methods are evaluated on the same held-out test clusters.

To test reconstruction under high noise, Figure~\ref{fig:l110}a shows results on a simulated length-110 benchmark (\emph{error rate: \textasciitilde16.5\%}) generated following prior work~\cite{treconlm}. Across nearly all coverages, DART achieves the lowest failure rate. Figure~\ref{fig:l110}b evaluates DART on the widely used Microsoft length-110 DNA-storage dataset (\emph{error rate: \textasciitilde5.9\%})~\cite{srinivasavaradhan2021trellis}. DART consistently outperforms both deep-learning and traditional baselines, achieving lower edit distances and failure rates across coverages. Notably, DART achieves these results without fine-tuning on the experimental dataset, indicating that the diffusion planner and autoregressive refinement generalize effectively to real sequencing errors and artifacts.

We further evaluate the variable-length DART model on the Chandak length-117 dataset (\emph{error rate: \textasciitilde10\%})~\cite{chandak}. DART substantially outperforms existing methods, including the fine-tuned variable-length TReconLM model. Since these reads originate from experiments independent of the synthetic data used for training and validation, the results also indicate that DART generalizes across sequencing conditions and error profiles not observed during training. Overall, DART consistently improves reconstruction quality on both synthetic and experimental DNA-storage datasets, with particularly large gains at low coverage, where reconstruction is most challenging.

In these results, we also observe that DART generalizes beyond the cluster sizes seen during training. All DART models are trained on synthetic clusters containing between two and ten sequencing reads. At test time, we evaluate the same models without further tuning on much larger clusters containing up to 185 reads. This tests whether DART can effectively leverage additional sequencing coverage outside its training regime. As cluster size increases beyond the training range, DART continues to improve, maintaining low edit distance and failure rate across coverages up to 185 reads. Traditional methods such as BBS and CPL also benefit from additional reads. However, this is not the case for the state-of-the-art deep learning model TReconLM, for which performance falls off after the coverage it was trained on. On the other hand, DART's performance scales smoothly without saturation in the tested range. This suggests that DART effectively integrates information from large read sets despite being trained on much smaller clusters.

\begin{figure}[t]
    \centering
    \resizebox{\columnwidth}{!}{
        \input{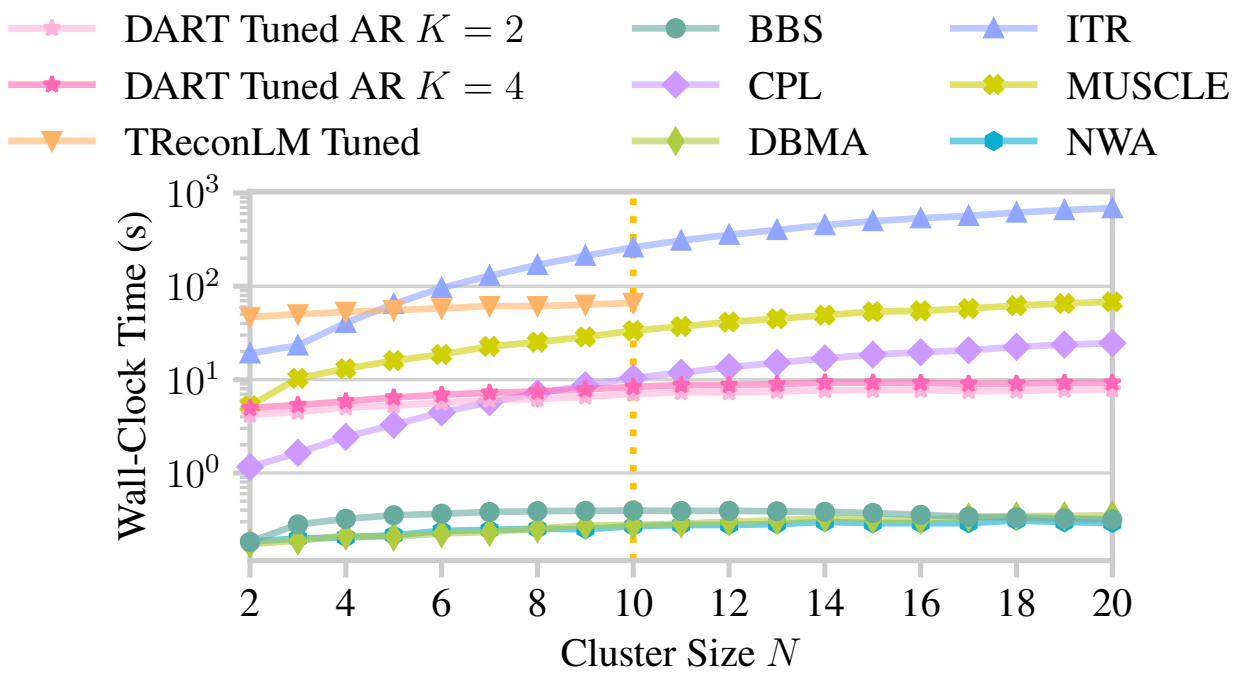}
    }
    \caption{Wall-clock time comparison on Microsoft's dataset. Algorithms were run on an AMD EPYC 7B12 CPU while DL models were run on NVIDIA H100.}
    \label{fig:time}
\end{figure}

Finally, we evaluate inference efficiency. Figure~\ref{fig:time} compares wall-clock reconstruction time on the Microsoft dataset. DART is faster than TReconLM while scaling more favorably with increasing coverage than computationally intensive traditional methods such as CPL.

\subsection{Ablation Study}

To assess the contribution of DART's individual components, we conduct ablation studies using the length-110 model on synthetic data. Except for the variable-length variant, all models use identical training data and optimization settings. In Table~\ref{tab:ablation}, we focus on the contribution of the autoregressive decoder and the number of diffusion refinement iterations \(K \in \{2,4,6,8\}\). We additionally evaluate a variable-length variant to examine the effect of removing the fixed-length assumption. Ablations of the axial encoder and latent-plan construction are reported in the Supplementary material.

\begin{table}[h!]
\centering
\small
\setlength{\tabcolsep}{5pt}
\begin{tabular}{lcc}
\toprule
\textbf{Model variant}
& \textbf{Edit distance}
& \textbf{Failure rate (\%)} \\
\midrule
DART (full, $K=4$) & 0.639 & 18.22 \\
\midrule
\multicolumn{3}{l}{\textit{Ablations}} \\
\quad Without AR refinement & 0.739 & 18.63 \\
\quad Variable length & 1.161 & 29.28 \\
\midrule
\multicolumn{3}{l}{\textit{Diffusion iterations}} \\
\quad $K=2$ & 0.642 & 18.25 \\
\quad $K=4$ & 0.639 & 18.22 \\
\quad $K=6$ & 0.637 & 18.22 \\
\quad $K=8$ & 0.637 & 18.21 \\
\bottomrule
\end{tabular}
\caption{Ablation study of DART using the length-110 model on synthetic data. Metrics are weighted averages over coverages \(N=2,\ldots,10\). Lower values are better.}
\label{tab:ablation}
\end{table}

Additional diffusion iterations provide modest improvements, with performance largely saturating by \(K=4\). We therefore use \(K=4\) in the remaining experiments as a favorable trade-off between accuracy and inference cost.

\begin{figure}[!h]
    \centering
    \includegraphics[width=0.8\linewidth]{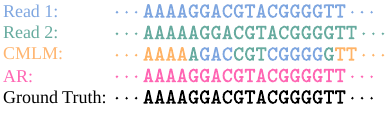}
    \caption{Example illustrating contribution of AR decoder.}
    \label{figure:case}
\end{figure}

Removing the AR decoder increases the mean edit distance from \(0.639\) to \(0.739\), indicating that the bidirectional diffusion planner alone leaves residual errors that benefit from causal refinement. Figure~\ref{figure:case} provides a qualitative example of the complementary role of the AR decoder on the L110 Microsoft dataset with \(N=2\). The two noisy reads provide conflicting local evidence, and the bidirectional CMLM planner produces an intermediate reconstruction that appears to combine bases supported by different reads. Although globally plausible, this mixture introduces a locally inconsistent sequence. By conditioning causally on the global plan, the AR head resolves this ambiguity and recovers the ground-truth sequence. Additional ablations comparing the axial and sequential encoders, latent-plan strategies, and performance across individual coverages are provided in the Supplementary material.

%% file: tex/discussion.tex
\section{Discussion \& Conclusion}
\label{sec:discussion}

Our experiments demonstrate that DART consistently improves trace reconstruction accuracy over prior deep learning and traditional methods on both synthetic and real DNA storage datasets, particularly at low sequencing coverage. Across the evaluated benchmarks, DART establishes a new state of the art in trace reconstruction for DNA storage. In DNA storage systems, these strand-level gains translate into system-level benefits, enabling full file recovery at lower sequencing coverage, thereby reducing sequencing costs.

DART also generalizes substantially beyond its training regime. Although trained only on clusters containing \(2\) to \(10\) reads, DART remains effective at coverages of up to \(185\) reads without retraining. In contrast, TReconLM~\cite{treconlm}, the previous state-of-the-art deep learning approach, is sensitive to coverage outside its training distribution. On L180, its success rate drops from \(96.4\%\) at \(N=10\) to \(82.1\%\) at \(N=11\). DART's ability to exploit substantially larger clusters makes it better suited to the naturally varying coverage encountered in DNA storage systems.

At the same time, DART shares some practical considerations common to deep learning based methods. Our strongest models are specialized to a fixed strand length, whereas traditional algorithms can generally operate across lengths. In DNA storage, however, strand length is typically fixed when the storage system is designed, making length-specific models practical. We additionally introduce a variable-length DART variant, using a length head and empty-token canvas expansion. This outperforms prior variable length models, although closing its remaining accuracy gap with fixed-length models remains future work.

Deep learning methods can also be slower than lightweight traditional reconstruction algorithms. However, reconstruction remains a small fraction of overall data decoding latency. In practice, sequencing and clustering dominate runtime by hours, making second or minute level differences in reconstruction relatively minor. Overall, our results suggest that diffusion-based global consensus combined with autoregressive local refinement provides an effective paradigm for trace reconstruction in DNA data storage.

%% file: tex/supplementary.tex
\onecolumn

\section{Supplementary}

\subsection{Detailed Architecture Figure}

\begin{figure}[h]
    \centering
    \includegraphics[width=0.9\linewidth]{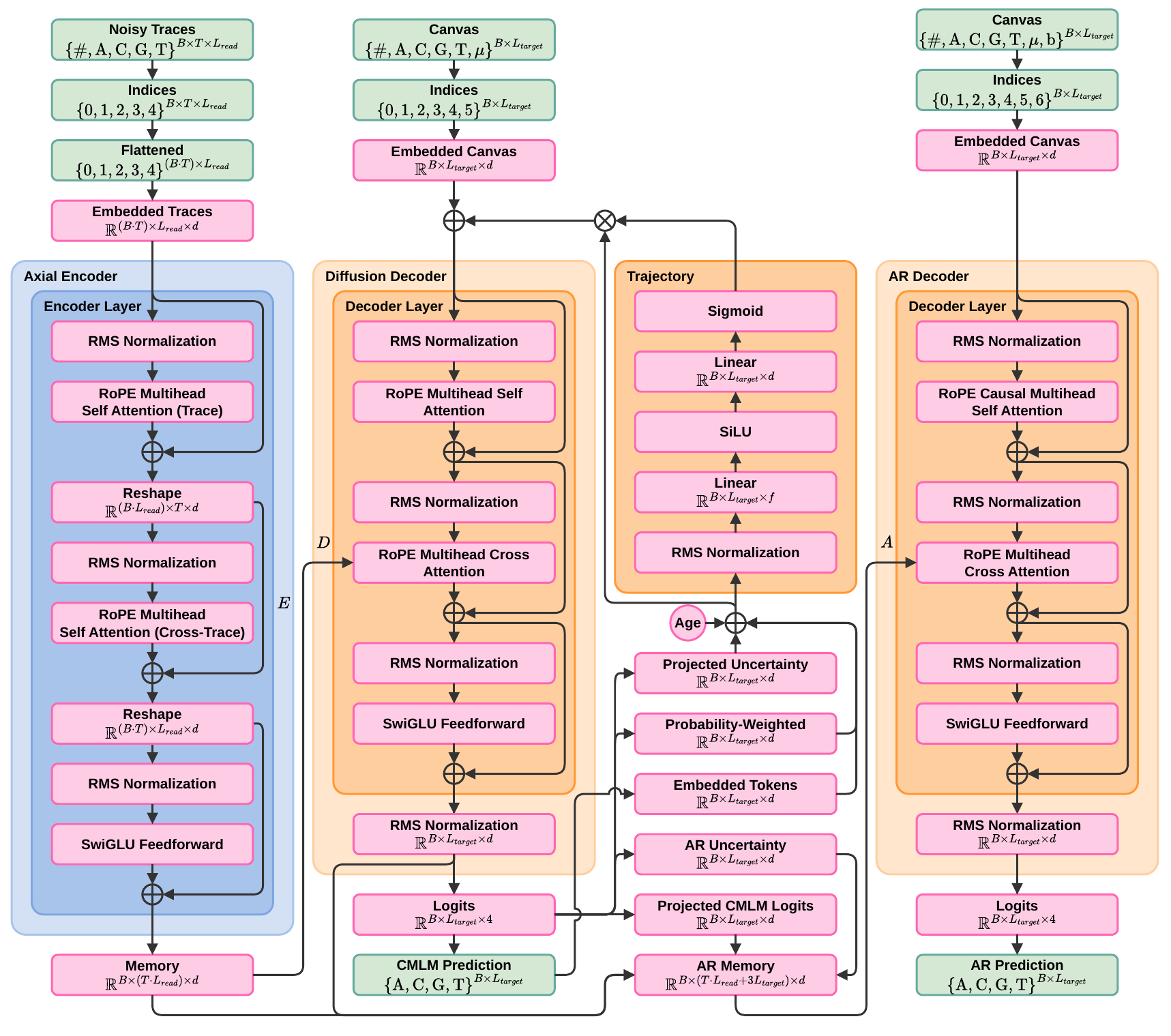}
    \caption{DART's detailed architecture.}
    \label{figure:architecture-supplementary}
\end{figure}

\subsection{Training Details}

\begin{table}[!ht]
    \centering
    \begin{tabular}{@{} clll @{}}
        \toprule
        \textbf{Phase} & \textbf{Setting} & \textbf{Target} & \textbf{Data} \\
        \midrule
        1 & Pretraining & CMLM Backbone, Length Head & New \\
        2 & Pretraining & AR Head & Repeated \\
        3 & Fine-tuning & CMLM Backbone, Length Head & New \\
        4 & Fine-tuning & AR Head & Repeated \\
        \bottomrule
    \end{tabular}
    \caption{Training settings and data.}
\end{table}

\clearpage

\begin{table}[!ht]
    \centering
    \begin{tabular}{@{} clccrrr @{}}
        \toprule
        \textbf{Phase} & \textbf{Details} & \textbf{Batch Size} & \textbf{Iterations} & \textbf{Learning Rate} & \textbf{Weight Decay} & \textbf{Early Stop} \\
        \midrule
        1 & L60 part 1* & 128 & 4,301,988 & 0.000022 & 0.0045 & 1,450,000 \\
        1 & L60 part 2 & 128 & 2,851,987 & 0.000011 & 0.0022 & 50,000 \\
        1 & L110 part 1 & 80 & 3,671,030 & 0.00004 & 0.01 & 900,000 \\
        1 & L110 part 2 & 80 & 2,771,030 & 0.00002 & 0.005 & 1,100,000 \\
        1 & L180 part 1 & 40 & 4,588,780 & 0.000028 & 0.007 & 1,350,000 \\
        1 & L180 part 2 & 40 & 3,238,780 & 0.000014 & 0.0035 & 50,000 \\
        1 & L180 part 3 & 40 & 3,188,780 & 0.00000035 & 0.00035 & 200,000 \\
        1 & L[1..200] part 1** & 32 & 9,177,575 & 0.000025 & 0.0063 & 3,250,000 \\
        1 & L[1..200] part 2*** & 32 & 5,927,575 & 0.000013 & 0.0032 & 1,050,000 \\
        2 & L60 & 160 & 156,250 & 0.0002 & 0.01 & - \\
        2 & L110 & 160 & 62,500 & 0.0002 & 0.01 & - \\
        2 & L180 & 160 & 125,000 & 0.0002 & 0.01 & - \\
        2 & L[1..200] & 128 & 195,313 & 0.00018 & 0.0089 & - \\
        3 & L60 Noisy-DNA & 16 & 82,500 & 0.0000089 & 0.0045 & - \\
        3 & L110 Microsoft**** & 32 & 442,224 & 0.000013 & 0.0063 & - \\
        3 & L[1..200] Chandak & 8 & 431,000 & 0.0000063 & 0.0032 & - \\
        4 & L60 Noisy-DNA & 16 & 82,500 & 0.000045 & 0.0045 & - \\
        4 & L110 Microsoft**** & 150 & 94,341 & 0.00014 & 0.014 & - \\
        4 & L[1..200] Chandak & 80 & 43,100 & 0.0001 & 0.01 & - \\
        \bottomrule
    \end{tabular}

    \vspace{1.5ex}
    \begin{minipage}{\linewidth}
        \footnotesize
        * 0.726\% warmup after transfer from 200M planned examples \\
        ** length weight = 1 and empty weight = 0.25 \\
        *** length weight = 0.25 and empty weight = 0.1 \\
        **** uniform $N$ instead of low $N$ training
    \end{minipage}
    \vspace{1ex}

    \caption{Training phases and hyperparameters.}
\end{table}

In direct comparison with TReconLM pretraining, we consumed 192,000,000 samples for L60 (as compared to 550,654,400), 160,000,000 for L110 (compared to 293,682,400), 64,000,000 for L180 (compared to 183,551,200), and 137,600,000 for the variable length model (compared to 183,964,800). For all training jobs, we applied the following configurations unless otherwise stated. 

\begin{table}[h!]
    \centering
    \begin{minipage}[t]{0.48\textwidth}
        \centering
        \begin{tabular}{ll}
        \toprule
        \textbf{Hyperparameter} & \textbf{Configuration} \\
        \midrule
        \textbf{$\boldsymbol{n_{\text{head}}}$} & 8 \\
        \textbf{$\boldsymbol{d}$} & 512 \\
        \textbf{$\boldsymbol{d_{\text{FFN}}}$} & 1,536 \\
        \textbf{Encoder Layers $\boldsymbol{E}$} & 6 \\
        \textbf{Decoder Layers $\boldsymbol{D}$} & 6 \\
        \textbf{Number of Iterations $\boldsymbol{K}$} & 4 \\
        \textbf{Trajectory Probability} & 0.65 \\
        \textbf{History} & (1, 2, 4) \\
        \textbf{Maximum History} & 4 \\
        \textbf{Adam $\boldsymbol{\beta}$} & (0.9, 0.999) \\
        \textbf{Cosine WSD Ratios} & (0.02, 0.88, 0.1) \\
        \textbf{Learning Rate Decay} & 0.1 \\
        \textbf{Dropout} & 0.1 \\
        \textbf{Parameters} & 55,178,244 \\
        \bottomrule
        \end{tabular}
        \caption{CMLM details.}
        \label{table:CMLM}
    \end{minipage}\hfill
    \begin{minipage}[t]{0.48\textwidth}
        \centering
        \begin{tabular}{ll}
        \toprule
        \textbf{Hyperparameter} & \textbf{Configuration} \\
        \midrule
        \textbf{Autoregressive Layers $\boldsymbol{A}$} & 2 \\
        \textbf{Adam $\boldsymbol{\beta}$} & (0.9, 0.999) \\
        \textbf{Cosine WSD Ratios} & (0.02, 0.78, 0.2) \\
        \textbf{Learning Rate Decay} & 0.2 \\
        \textbf{Total Parameters} & 64,120,328 \\
        \bottomrule
        \end{tabular}
        \caption{AR head details.}
        \label{table:AR}
    \end{minipage}
\end{table}

The model is trained on a standard Warmup-Stable-Decay (WSD) scheduler. For the variable length model, the backbone parameters are 56,277,198 and total parameters are 65,220,819. For reference, TReconLM has a model size of 37,765,632 parameters. Unless otherwise stated, each neural result is reported from one trained checkpoint, and test metrics are aggregated over the held-out clusters or deterministic fixed-\(N\) subsamples described above. Synthetic data generation, dynamic subclustering, and benchmark subsampling use fixed random seeds recorded in the released configuration files.

During training, we generally scaled the learning rate according to the following formula:

\begin{equation}
    \begin{split}
        \text{learning rate}_{\text{new}} = \text{learning rate}_{\text{base}} &\cdot \sqrt{\frac{\text{batch size}_{\text{new}}}{\text{batch size}_{\text{base}}} \cdot \frac{\text{depth}_{\text{base}}}{\text{depth}_{\text{new}}}}
    \end{split}
\end{equation}

\subsection{Real Dataset Preprocessing}

\subsubsection{L60 Noisy-DNA}

Our preprocessing process for Noisy-DNA directly mirrors that of TReconLM's, splitting the dataset (16,383 clusters) into 80\% train (13,106 clusters), 10\% validation (1,638 clusters), and 10\% test (1,639 clusters). We also perform dynamic subclustering specifically during training. However, we chose to dynamically sample low $N$ more with $P(N = n) \propto 1 / n$ instead of uniform. For validation, we obtained 15,578 examples after precomputing fixed subclusters after dropping reads outside the range of $[55, 70]$ and capping at $10$ reads.

We preferred to test with all 1,639 clusters uncapped, where we performed seeded subclustering to obtain close to $1,000$ clusters for each $N$. For each $N$ from $2$ to $20$, we filter out clusters with insufficient reads to qualify before randomly choosing $1,000$ of them, subsampled to $N$ reads.

\subsubsection{L110 Microsoft}

Similar to Noisy-DNA, we obtained 7,976 train clusters, 998 validation clusters, and 1,000 test clusters. Precomputing fixed subclusters, we obtained 4,977 validation samples. Again, we subsampled $1,000$ examples directly from the 1,000 test clusters. 

\subsubsection{L117 Chandak}

Finally, for Chandak, we obtained 3,115 train clusters, 877 validation clusters, and 815 test clusters. We precomputed 8,212 subclusters for validation. Identical to TReconLM's paper, experiments 4, 8, 9, and 12 were selected for training, experiment 10 for validation, and experiment 11 for testing.

Below, we present the distribution of our dynamically sampled test dataset.

\begin{table}[htbp]
    \centering
    \resizebox{\textwidth}{!}{%
    \begin{tabular}{l ccccccccccccccccccc}
        \toprule

         & 2 & 3 & 4 & 5 & 6 & 7 & 8 & 9 & 10 & 11 & 12 & 13 & 14 & 15 & 16 & 17 & 18 & 19 & 20 \\
        \midrule
        Noisy-DNA & 1000 & 1000 & 1000 & 1000 & 1000 & 1000 & 1000 & 1000 & 1000 & 1000 & 1000 & 1000 & 1000 & 1000 & 1000 & 1000 & 1000 & 1000 & 1000 \\
        Microsoft & 999 & 999 & 996 & 990 & 984 & 968 & 950 & 927 & 905 & 877 & 849 & 814 & 788 & 754 & 709 & 663 & 637 & 610 & 581 \\
        Chandak & 815 & 815 & 815 & 814 & 810 & 809 & 805 & 801 & 796 & 791 & 789 & 787 & 783 & 776 & 773 & 767 & 763 & 757 & 753 \\
        \bottomrule
    \end{tabular}%
    }
    \caption{Test dataset distributions across $N$}
\end{table}

\subsection{Variable-Length DART}
\label{sec:variable_length_dart}

The fixed-length DART models assume that the target strand length is known, so the CMLM decoder uses a canvas of length \(L\). For variable-length reconstruction, the target length is unknown. We therefore add three components: a length prediction head, an explicit empty token for the CMLM canvas, and length-aware batching.

\subsubsection{Length prediction head.}
The length head is attached to the encoder output. After the noisy reads are encoded, we average-pool the non-padding encoder memory tokens to obtain a single cluster representation. A small MLP then predicts a categorical distribution over possible target lengths from \(1\) to \(L_{maximum}\). The length head is trained with cross-entropy against the true strand length. This objective encourages the encoder to preserve global information about the amount of sequence content present in the reads.

\subsubsection{Expanded CMLM canvas.}
The CMLM decoder predicts over \(\{A,C,G,T,\epsilon\}\), where \(\epsilon\) is an empty token. During training, each example is assigned a canvas length
\[
L_{canvas}=\left\lceil \rho \ell^\star \right\rceil,
\]
where \(\ell^\star\) is the true strand length and \(\rho\) is either randomly sampled from a preset range or fixed for real-data fine-tuning. The first \(\ell^\star\) canvas positions are supervised with the true bases, while the remaining positions up to \(L_{canvas}\) are supervised as empty tokens. Positions beyond \(L_{canvas}\) are padding and ignored by the loss. The empty-token loss is down-weighted so that the model learns termination behavior without allowing the many empty positions to dominate base reconstruction.

\subsubsection{Training objective.}
The variable-length backbone is trained with the usual CMLM reconstruction loss, the empty-token loss on the expanded canvas tail, and the length prediction loss. In practice, this means that the model learns two related tasks, reconstructing the strand content and estimating how much of the canvas should contain real bases. For fixed-length real-data fine-tuning, we use the known dataset length and a deterministic expansion ratio, such as \(1.1\), so the model can adapt to dataset-specific errors while retaining the same empty-token termination mechanism.

\subsubsection{Batching.}
Examples in a batch may have different true lengths and different sampled canvas lengths. The implementation pads each batch to the largest canvas length in that batch. For synthetic variable-length training, length-bucket batching groups examples with similar lengths before batching, which reduces padding and avoids spending excessive computation on very short examples padded to long canvases.

\subsubsection{Inference.}
At inference time, the length head first predicts a length \(\hat{\ell}\). The CMLM canvas is then expanded to \(\lceil \gamma\hat{\ell}\rceil\), where \(\gamma\ge 1\) gives the model extra space to place empty tokens. The CMLM decoder predicts bases and empty tokens over this canvas, and empty tokens are removed from the final reconstruction. When the true length is known for a controlled comparison, we can instead use a fixed canvas derived from the known length while keeping the model unchanged.

\subsubsection{Autoregressive refinement.}
For the variable-length model, the AR head uses an \(\mathtt{EOS}\) token. The CMLM canvas may contain extra empty-token positions for planning, but the AR head generates the final sequence causally and stops by predicting \(\mathtt{EOS}\). Thus, the CMLM branch learns a soft variable-length canvas, while the AR branch learns explicit sequence termination.

\subsubsection{Variable-Length Experiments}

We evaluate the variable-length model on fixed synthetic lengths and real datasets to test whether a single model can replace length-specific models. For fixed-length comparisons, we report both guided inference, where the canvas is constructed from the known target length, and unguided inference, where the length head determines the canvas size. Guided inference isolates reconstruction quality, while unguided inference measures the full variable-length pipeline.

We also observed that the AR head can benefit from a slightly expanded latent canvas at inference. A larger canvas gives the model more room to represent uncertainty and termination, but it can introduce a train-test mismatch if the AR head was trained only with an unexpanded canvas. For this reason, the real-data AR fine-tuning stage uses the same expanded-canvas regime used during evaluation.

\subsection{Additional Results}

Here we provide the full set of comparisons across the real and synthetic benchmarks. The main paper focuses on the most representative results, while this section reports all tested methods across cluster sizes \(N=2,\ldots,20\).

\begin{figure}[!h]
    \centering
    \resizebox{\textwidth}{!}{
        \input{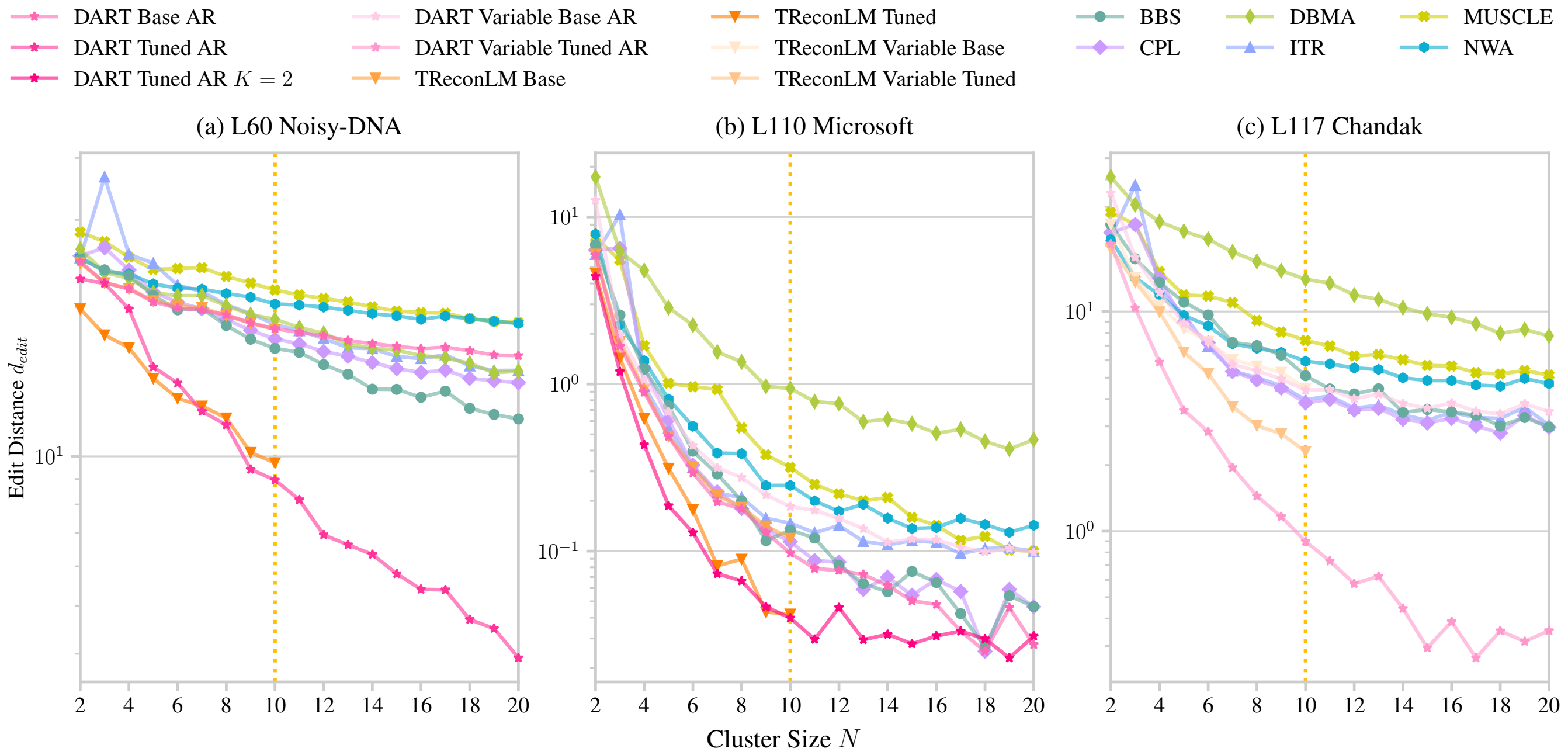}
    }
    \caption{Full comparison on real datasets. The y-axis reports edit distance, so lower is better. The dotted vertical line marks \(N=10\), the maximum read count used during standard training.}
    \label{fig:real}
\end{figure}

Figure~\ref{fig:real} shows the real-data benchmark results for Noisy-DNA, Microsoft, and Chandak. DART generally improves as \(N\) increases, showing that the model can exploit additional read evidence rather than saturating immediately at the training cap. The real datasets also highlight differences between sequencing conditions where Microsoft is relatively easier, while Noisy-DNA and Chandak expose more difficult low-coverage and high-error regimes.

\begin{figure}[!h]
    \centering
    \resizebox{\textwidth}{!}{
        \input{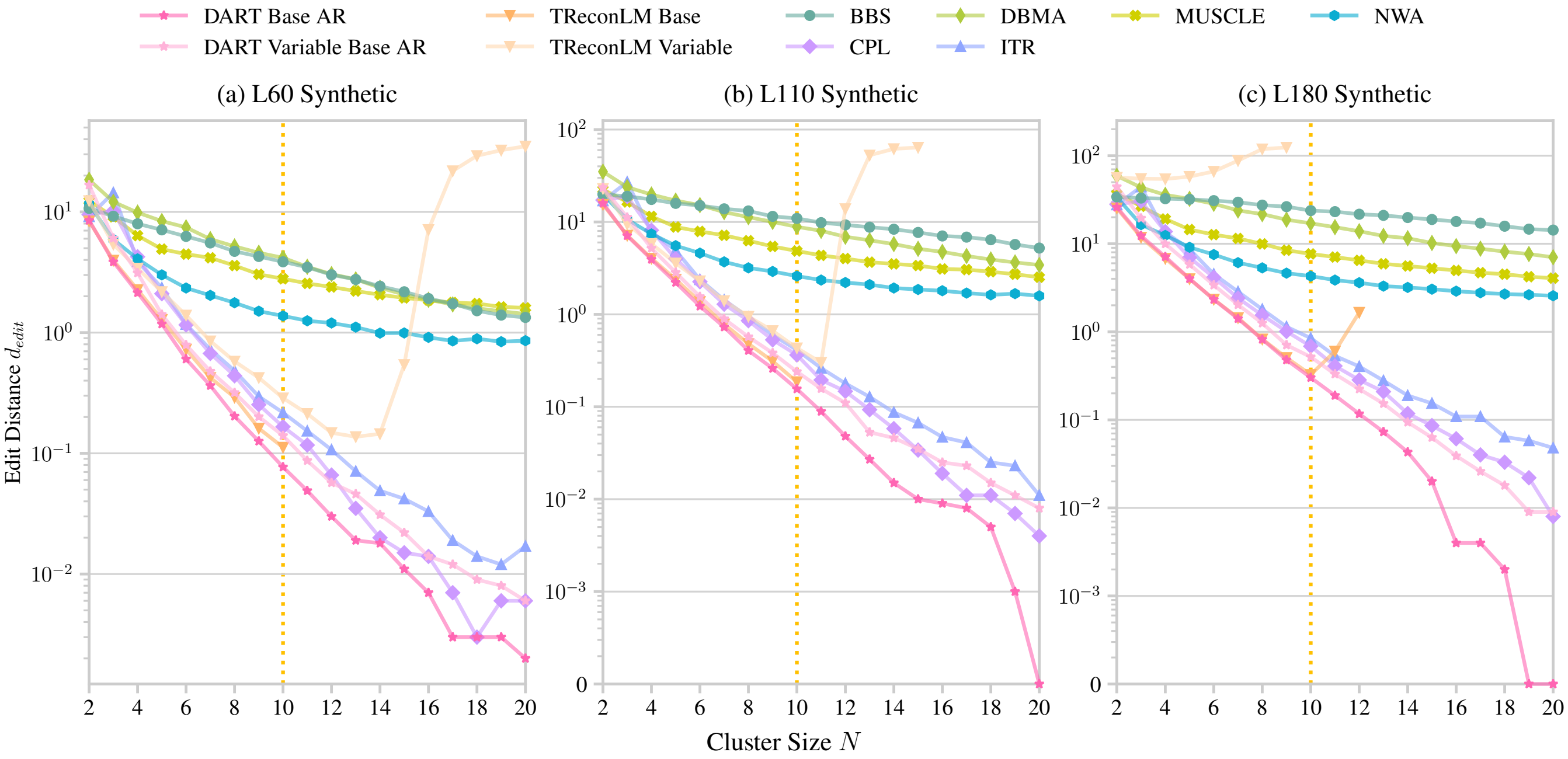}
    }
    \caption{Full comparison on synthetic datasets at \(L=60\), \(L=110\), and \(L=180\). All methods are evaluated on deterministic fixed-\(N\) subsets.}
    \label{fig:synthetic}
\end{figure}

Figure~\ref{fig:synthetic} reports the corresponding synthetic benchmarks at \(L=60\), \(L=110\), and \(L=180\). These experiments isolate the reconstruction behavior under the controlled TReconLM noise channel. The results show that DART scales consistently across sequence lengths and benefits strongly from higher read coverage. In contrast, several classical baselines improve more slowly with \(N\), especially at longer sequence lengths, reflecting the difficulty of resolving indels and substitutions using local consensus rules alone.

\subsection{Additional Experiments}

\subsubsection{Experiments with Sequential and Axial Encoder}

We tested a sequential DART encoder that processes each noisy read as an independent sequence. In this setting, self-attention is applied along the positions of a single read, but reads do not directly exchange information inside the encoder. Cross-read comparison is therefore delayed until the CMLM and AR decoders attend to the full encoder memory. This design preserves the raw evidence from each read, but it also makes the decoder responsible for both alignment-like evidence aggregation and final reconstruction.

\begin{figure}[!h]
    \centering
    \resizebox{0.57\textwidth}{!}{
        \input{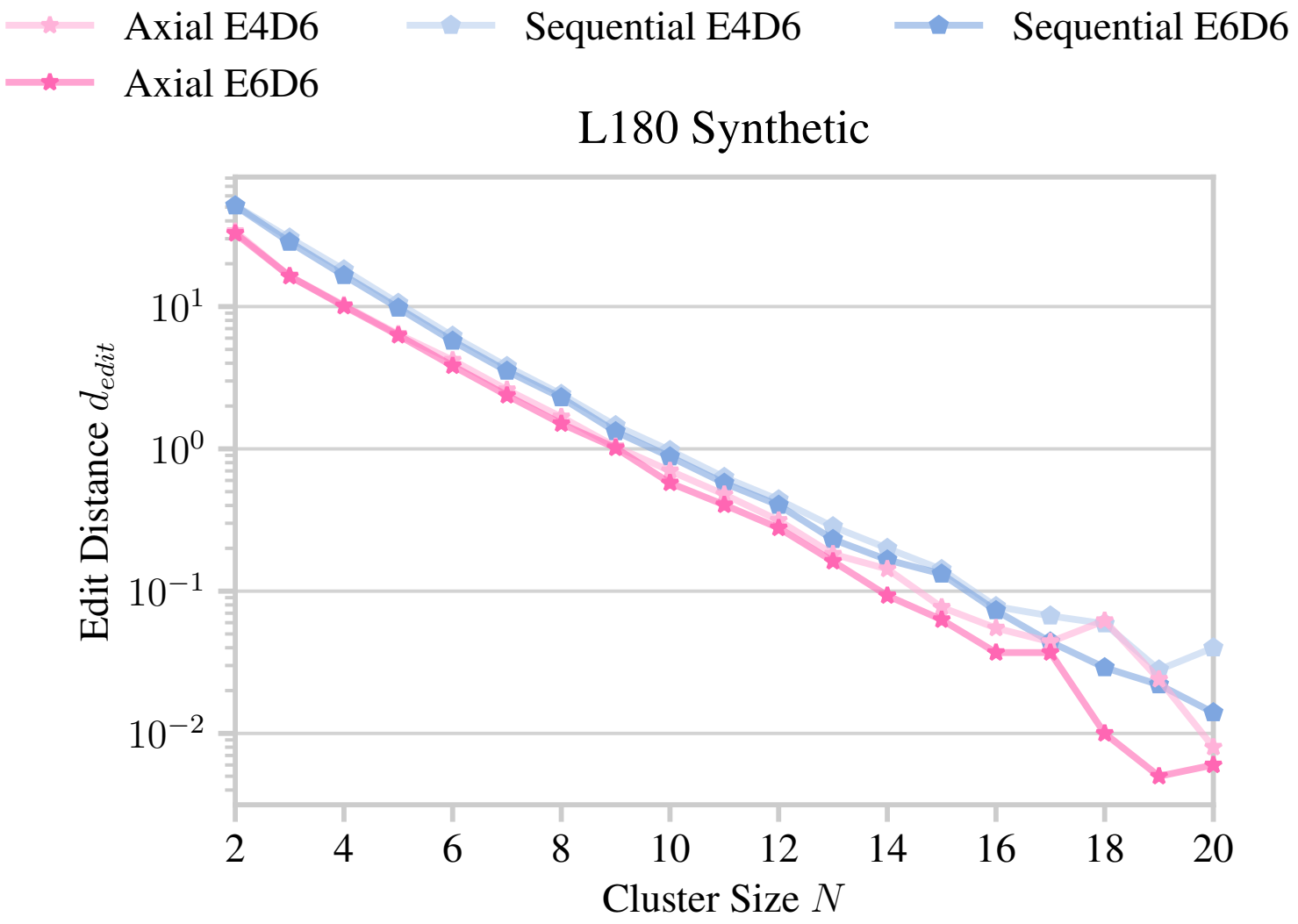}
    }
    \caption{Comparison between sequential and axial DART encoders.}
    \label{fig:sequential}
\end{figure}

Figure~\ref{fig:sequential} compares sequential and axial encoders under matched training settings. The axial models consistently outperform the corresponding sequential models, indicating that delaying all cross-read interaction to the decoder is suboptimal. The improvement is especially important because it suggests that part of the reconstruction problem can be solved before decoding, allowing the decoder to operate on a richer and more consensus-aware memory. At the same time, encoder depth remains useful where deeper axial encoders generally provide stronger performance, supporting the use of the six-layer encoder in the main DART models.

\begin{table}[!ht]
    \centering
    \begin{tabular}{@{} clccrr @{}}
        \toprule
        \textbf{Phase} & \textbf{Details} & \textbf{Batch Size} & \textbf{Iterations} & \textbf{Learning Rate} & \textbf{Weight Decay} \\
        \midrule
        1 & L180 Sequential E4D6 & 10 & 1,000,000 & 0.000015 & 0.01 \\
        1 & L180 Sequential E6D6 & 10 & 1,000,000 & 0.000014 & 0.01 \\
        1 & L180 Axial E4D6 & 10 & 1,000,000 & 0.000015 & 0.01 \\
        1 & L180 Axial E6D6 & 10 & 1,000,000 & 0.000014 & 0.01 \\
        \bottomrule
    \end{tabular}
    \caption{L180 sequential versus axial experiment training details.}
\end{table}

\subsubsection{Latent Scheduling Experiments}

The AR head conditions on latent information produced by the CMLM decoder. We therefore evaluate how this latent canvas should be constructed before autoregressive refinement. First, \(\mathtt{entropy}\) scheduling selects the filled positions by model confidence. Specifically, after each CMLM pass, positions are ranked by the maximum predicted token probability, and the top positions are copied into the next latent canvas.

In \(\mathtt{halton}\) scheduling, the number of filled positions is the same, but the ordering is independent of model confidence. Positions are selected according to a base-2 Halton, equivalently van der Corput, ordering over physical canvas indices. Thus, at step \(k\), the first \(m_k\) positions in this low-discrepancy order are filled. This gives spatially distributed evidence across the strand and avoids concentrating early latent information only in locally confident regions.

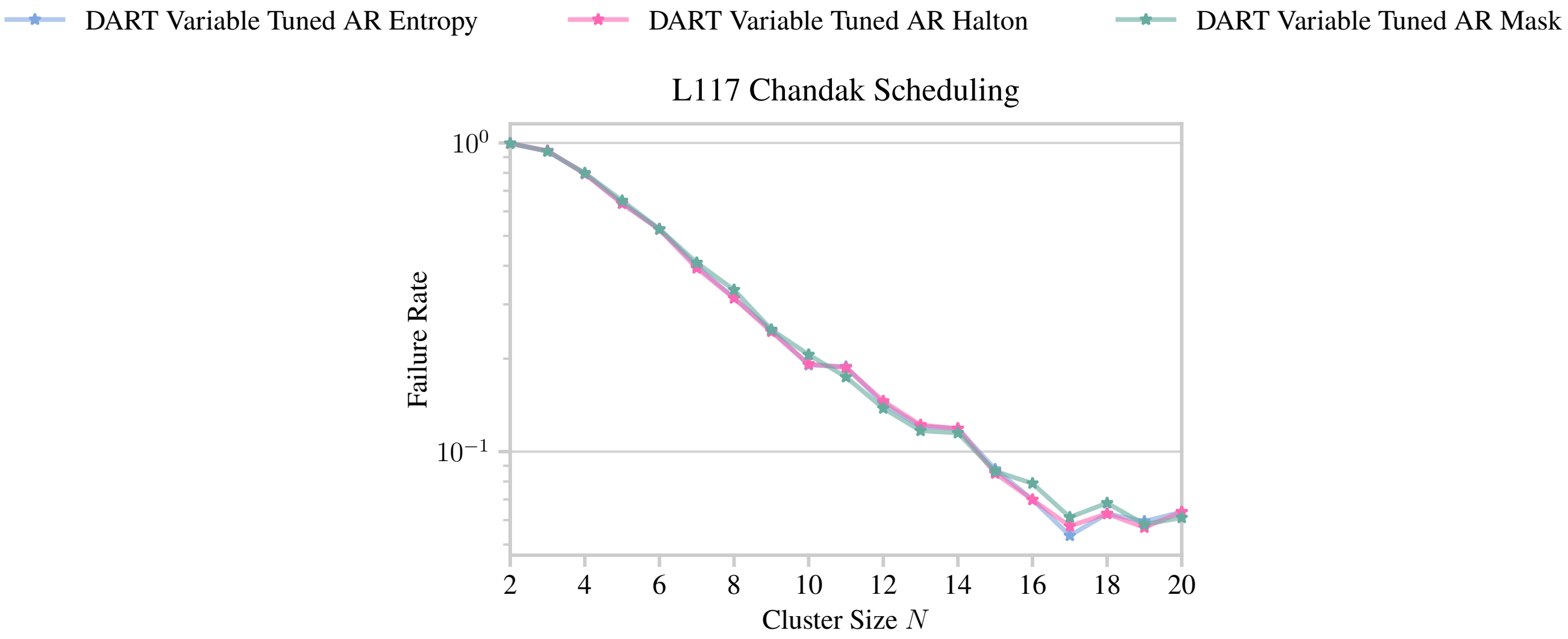
\begin{figure}[!h]
    \centering
    \resizebox{\textwidth}{!}{
        \input{figures/scheduling.pgf}
    }
    \caption{Comparison between latent scheduling methods \(\mathtt{entropy}\), \(\mathtt{halton}\), and \(\mathtt{mask}\). Lower failure rate is better.}
    \label{fig:scheduling}
\end{figure}

The \(\mathtt{mask}\) schedule corresponds to a single all-mask latent pass without intermediate token commitment. The AR head still receives CMLM hidden states, projected logits, projected uncertainty, and read memory, but it does not receive a partially committed CMLM draft. In contrast, \(\mathtt{entropy}\) and \(\mathtt{halton}\) perform iterative latent rollouts before AR decoding. Figure~\ref{fig:scheduling} shows that all three schedules perform similarly on Chandak. Within the training coverage range \(N=2,\ldots,10\), \(\mathtt{halton}\) and \(\mathtt{entropy}\) are consistently better than \(\mathtt{mask}\), suggesting that iterative latent commitments provide a modest benefit when the test distribution matches the finetuning coverage range. For larger \(N\), the differences are small and less consistent, indicating that the AR head can still exploit the latent CMLM representation even without explicit rollout commitments.

\subsubsection{Experiments with Large \(N\)}

The standard training setup samples at most \(10\) reads per cluster. However, real DNA storage datasets can contain substantially larger clusters, and an effective reconstruction model should be able to use this additional evidence at inference time. To test this behavior, we evaluate the variable-length DART model on the Chandak test set using all available reads, up to a cap of 200 reads per cluster.

\begin{figure}[H]
    \centering
    \resizebox{\textwidth}{!}{
        \input{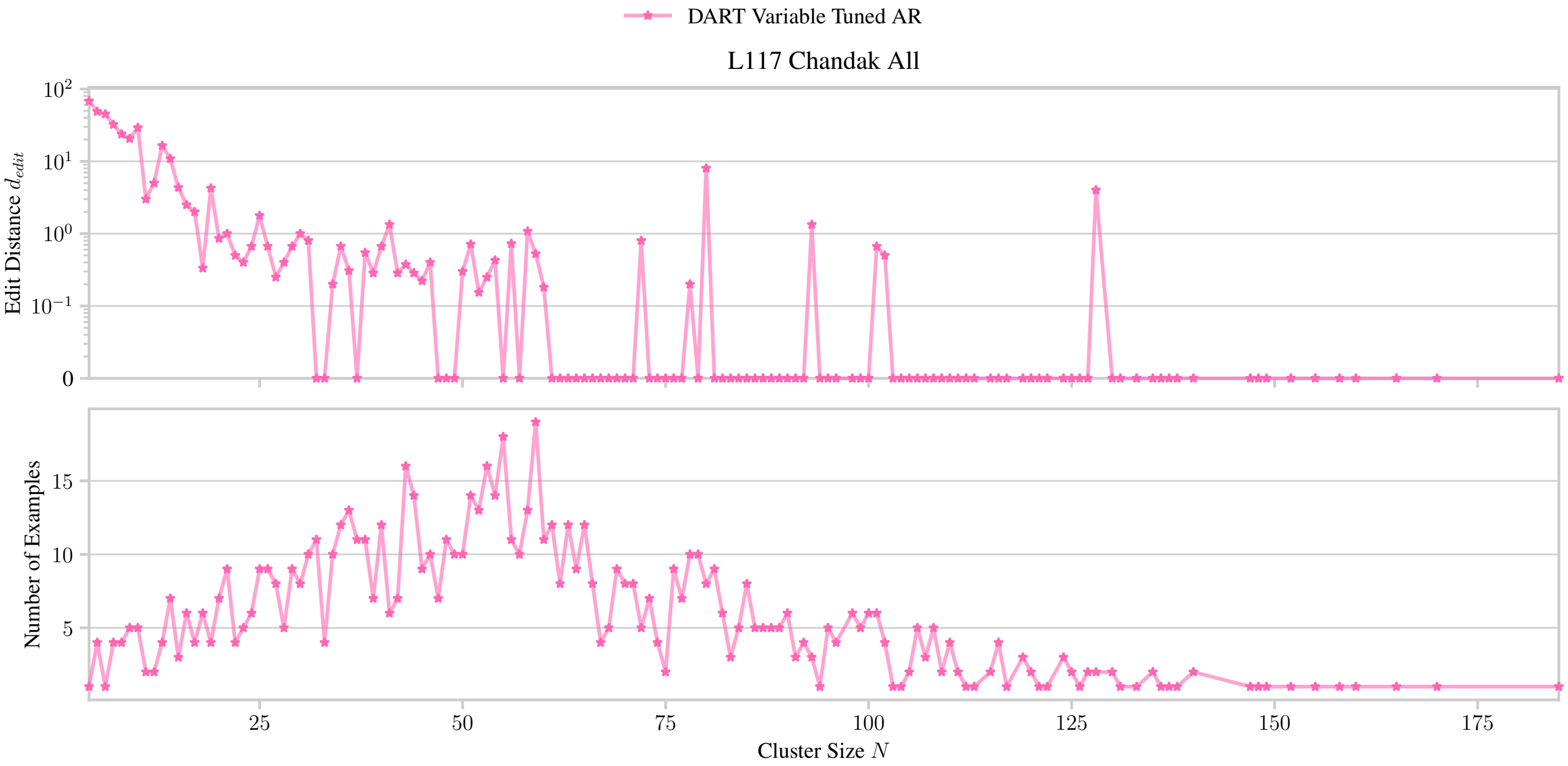}
    }
    \caption{Large-\(N\) evaluation on the Chandak test set. The upper panel shows edit distance when increasingly many reads are provided to DART, and the lower panel shows the number of available examples at each \(N\).}
    \label{fig:all}
\end{figure}

Figure~\ref{fig:all} shows edit distance as a function of the number of reads provided to the model. The upper panel reports reconstruction error, while the lower panel reports the number of test examples available at each coverage. DART continues to improve as more reads are added, and the edit distance approaches zero for many high-coverage clusters. This suggests that the axial encoder and AR refinement module can exploit read counts far beyond the \(N\le 10\) range used during training.

The high-\(N\) region should be interpreted with some caution because fewer clusters are available at very large coverages, as shown in the lower panel. The occasional spikes in edit distance therefore reflect both genuine difficult examples and increased statistical noise from smaller sample sizes. Nevertheless, the overall trend indicates that DART can generalize to substantially larger read sets without requiring architectural changes or retraining.

%% file: figures/scheduling.pgf
\begingroup%
\makeatletter%
\begin{pgfpicture}%
\pgfpathrectangle{\pgfpointorigin}{\pgfqpoint{9.539123in}{3.771107in}}%
\pgfusepath{use as bounding box, clip}%
\begin{pgfscope}%
\pgfsetbuttcap%
\pgfsetmiterjoin%
\definecolor{currentfill}{rgb}{1.000000,1.000000,1.000000}%
\pgfsetfillcolor{currentfill}%
\pgfsetlinewidth{0.000000pt}%
\definecolor{currentstroke}{rgb}{1.000000,1.000000,1.000000}%
\pgfsetstrokecolor{currentstroke}%
\pgfsetdash{}{0pt}%
\pgfpathmoveto{\pgfqpoint{0.000000in}{0.000000in}}%
\pgfpathlineto{\pgfqpoint{9.539122in}{0.000000in}}%
\pgfpathlineto{\pgfqpoint{9.539122in}{3.771107in}}%
\pgfpathlineto{\pgfqpoint{0.000000in}{3.771107in}}%
\pgfpathlineto{\pgfqpoint{0.000000in}{0.000000in}}%
\pgfpathclose%
\pgfusepath{fill}%
\end{pgfscope}%
\begin{pgfscope}%
\pgfsetbuttcap%
\pgfsetmiterjoin%
\definecolor{currentfill}{rgb}{1.000000,1.000000,1.000000}%
\pgfsetfillcolor{currentfill}%
\pgfsetlinewidth{0.000000pt}%
\definecolor{currentstroke}{rgb}{0.000000,0.000000,0.000000}%
\pgfsetstrokecolor{currentstroke}%
\pgfsetstrokeopacity{0.000000}%
\pgfsetdash{}{0pt}%
\pgfpathmoveto{\pgfqpoint{3.053637in}{0.469906in}}%
\pgfpathlineto{\pgfqpoint{7.038270in}{0.469906in}}%
\pgfpathlineto{\pgfqpoint{7.038270in}{3.027692in}}%
\pgfpathlineto{\pgfqpoint{3.053637in}{3.027692in}}%
\pgfpathlineto{\pgfqpoint{3.053637in}{0.469906in}}%
\pgfpathclose%
\pgfusepath{fill}%
\end{pgfscope}%
\begin{pgfscope}%
\pgfsetbuttcap%
\pgfsetroundjoin%
\definecolor{currentfill}{rgb}{0.800000,0.800000,0.800000}%
\pgfsetfillcolor{currentfill}%
\pgfsetlinewidth{1.505625pt}%
\definecolor{currentstroke}{rgb}{0.800000,0.800000,0.800000}%
\pgfsetstrokecolor{currentstroke}%
\pgfsetdash{}{0pt}%
\pgfsys@defobject{currentmarker}{\pgfqpoint{0.000000in}{-0.069444in}}{\pgfqpoint{0.000000in}{0.000000in}}{%
\pgfpathmoveto{\pgfqpoint{0.000000in}{0.000000in}}%
\pgfpathlineto{\pgfqpoint{0.000000in}{-0.069444in}}%
\pgfusepath{stroke,fill}%
}%
\begin{pgfscope}%
\pgfsys@transformshift{3.053637in}{0.469906in}%
\pgfsys@useobject{currentmarker}{}%
\end{pgfscope}%
\end{pgfscope}%
\begin{pgfscope}%
\definecolor{textcolor}{rgb}{0.000000,0.000000,0.000000}%
\pgfsetstrokecolor{textcolor}%
\pgfsetfillcolor{textcolor}%
\pgftext[x=3.053637in,y=0.351851in,,top]{\color{textcolor}{\rmfamily\fontsize{12.000000}{14.400000}\selectfont\catcode`\^=\active\def^{\ifmmode\sp\else\^{}\fi}\catcode`\%=\active\def
\end{pgfscope}%
\begin{pgfscope}%
\pgfsetbuttcap%
\pgfsetroundjoin%
\definecolor{currentfill}{rgb}{0.800000,0.800000,0.800000}%
\pgfsetfillcolor{currentfill}%
\pgfsetlinewidth{1.505625pt}%
\definecolor{currentstroke}{rgb}{0.800000,0.800000,0.800000}%
\pgfsetstrokecolor{currentstroke}%
\pgfsetdash{}{0pt}%
\pgfsys@defobject{currentmarker}{\pgfqpoint{0.000000in}{-0.069444in}}{\pgfqpoint{0.000000in}{0.000000in}}{%
\pgfpathmoveto{\pgfqpoint{0.000000in}{0.000000in}}%
\pgfpathlineto{\pgfqpoint{0.000000in}{-0.069444in}}%
\pgfusepath{stroke,fill}%
}%
\begin{pgfscope}%
\pgfsys@transformshift{3.496374in}{0.469906in}%
\pgfsys@useobject{currentmarker}{}%
\end{pgfscope}%
\end{pgfscope}%
\begin{pgfscope}%
\definecolor{textcolor}{rgb}{0.000000,0.000000,0.000000}%
\pgfsetstrokecolor{textcolor}%
\pgfsetfillcolor{textcolor}%
\pgftext[x=3.496374in,y=0.351851in,,top]{\color{textcolor}{\rmfamily\fontsize{12.000000}{14.400000}\selectfont\catcode`\^=\active\def^{\ifmmode\sp\else\^{}\fi}\catcode`\%=\active\def
\end{pgfscope}%
\begin{pgfscope}%
\pgfsetbuttcap%
\pgfsetroundjoin%
\definecolor{currentfill}{rgb}{0.800000,0.800000,0.800000}%
\pgfsetfillcolor{currentfill}%
\pgfsetlinewidth{1.505625pt}%
\definecolor{currentstroke}{rgb}{0.800000,0.800000,0.800000}%
\pgfsetstrokecolor{currentstroke}%
\pgfsetdash{}{0pt}%
\pgfsys@defobject{currentmarker}{\pgfqpoint{0.000000in}{-0.069444in}}{\pgfqpoint{0.000000in}{0.000000in}}{%
\pgfpathmoveto{\pgfqpoint{0.000000in}{0.000000in}}%
\pgfpathlineto{\pgfqpoint{0.000000in}{-0.069444in}}%
\pgfusepath{stroke,fill}%
}%
\begin{pgfscope}%
\pgfsys@transformshift{3.939111in}{0.469906in}%
\pgfsys@useobject{currentmarker}{}%
\end{pgfscope}%
\end{pgfscope}%
\begin{pgfscope}%
\definecolor{textcolor}{rgb}{0.000000,0.000000,0.000000}%
\pgfsetstrokecolor{textcolor}%
\pgfsetfillcolor{textcolor}%
\pgftext[x=3.939111in,y=0.351851in,,top]{\color{textcolor}{\rmfamily\fontsize{12.000000}{14.400000}\selectfont\catcode`\^=\active\def^{\ifmmode\sp\else\^{}\fi}\catcode`\%=\active\def
\end{pgfscope}%
\begin{pgfscope}%
\pgfsetbuttcap%
\pgfsetroundjoin%
\definecolor{currentfill}{rgb}{0.800000,0.800000,0.800000}%
\pgfsetfillcolor{currentfill}%
\pgfsetlinewidth{1.505625pt}%
\definecolor{currentstroke}{rgb}{0.800000,0.800000,0.800000}%
\pgfsetstrokecolor{currentstroke}%
\pgfsetdash{}{0pt}%
\pgfsys@defobject{currentmarker}{\pgfqpoint{0.000000in}{-0.069444in}}{\pgfqpoint{0.000000in}{0.000000in}}{%
\pgfpathmoveto{\pgfqpoint{0.000000in}{0.000000in}}%
\pgfpathlineto{\pgfqpoint{0.000000in}{-0.069444in}}%
\pgfusepath{stroke,fill}%
}%
\begin{pgfscope}%
\pgfsys@transformshift{4.381848in}{0.469906in}%
\pgfsys@useobject{currentmarker}{}%
\end{pgfscope}%
\end{pgfscope}%
\begin{pgfscope}%
\definecolor{textcolor}{rgb}{0.000000,0.000000,0.000000}%
\pgfsetstrokecolor{textcolor}%
\pgfsetfillcolor{textcolor}%
\pgftext[x=4.381848in,y=0.351851in,,top]{\color{textcolor}{\rmfamily\fontsize{12.000000}{14.400000}\selectfont\catcode`\^=\active\def^{\ifmmode\sp\else\^{}\fi}\catcode`\%=\active\def
\end{pgfscope}%
\begin{pgfscope}%
\pgfsetbuttcap%
\pgfsetroundjoin%
\definecolor{currentfill}{rgb}{0.800000,0.800000,0.800000}%
\pgfsetfillcolor{currentfill}%
\pgfsetlinewidth{1.505625pt}%
\definecolor{currentstroke}{rgb}{0.800000,0.800000,0.800000}%
\pgfsetstrokecolor{currentstroke}%
\pgfsetdash{}{0pt}%
\pgfsys@defobject{currentmarker}{\pgfqpoint{0.000000in}{-0.069444in}}{\pgfqpoint{0.000000in}{0.000000in}}{%
\pgfpathmoveto{\pgfqpoint{0.000000in}{0.000000in}}%
\pgfpathlineto{\pgfqpoint{0.000000in}{-0.069444in}}%
\pgfusepath{stroke,fill}%
}%
\begin{pgfscope}%
\pgfsys@transformshift{4.824585in}{0.469906in}%
\pgfsys@useobject{currentmarker}{}%
\end{pgfscope}%
\end{pgfscope}%
\begin{pgfscope}%
\definecolor{textcolor}{rgb}{0.000000,0.000000,0.000000}%
\pgfsetstrokecolor{textcolor}%
\pgfsetfillcolor{textcolor}%
\pgftext[x=4.824585in,y=0.351851in,,top]{\color{textcolor}{\rmfamily\fontsize{12.000000}{14.400000}\selectfont\catcode`\^=\active\def^{\ifmmode\sp\else\^{}\fi}\catcode`\%=\active\def
\end{pgfscope}%
\begin{pgfscope}%
\pgfsetbuttcap%
\pgfsetroundjoin%
\definecolor{currentfill}{rgb}{0.800000,0.800000,0.800000}%
\pgfsetfillcolor{currentfill}%
\pgfsetlinewidth{1.505625pt}%
\definecolor{currentstroke}{rgb}{0.800000,0.800000,0.800000}%
\pgfsetstrokecolor{currentstroke}%
\pgfsetdash{}{0pt}%
\pgfsys@defobject{currentmarker}{\pgfqpoint{0.000000in}{-0.069444in}}{\pgfqpoint{0.000000in}{0.000000in}}{%
\pgfpathmoveto{\pgfqpoint{0.000000in}{0.000000in}}%
\pgfpathlineto{\pgfqpoint{0.000000in}{-0.069444in}}%
\pgfusepath{stroke,fill}%
}%
\begin{pgfscope}%
\pgfsys@transformshift{5.267322in}{0.469906in}%
\pgfsys@useobject{currentmarker}{}%
\end{pgfscope}%
\end{pgfscope}%
\begin{pgfscope}%
\definecolor{textcolor}{rgb}{0.000000,0.000000,0.000000}%
\pgfsetstrokecolor{textcolor}%
\pgfsetfillcolor{textcolor}%
\pgftext[x=5.267322in,y=0.351851in,,top]{\color{textcolor}{\rmfamily\fontsize{12.000000}{14.400000}\selectfont\catcode`\^=\active\def^{\ifmmode\sp\else\^{}\fi}\catcode`\%=\active\def
\end{pgfscope}%
\begin{pgfscope}%
\pgfsetbuttcap%
\pgfsetroundjoin%
\definecolor{currentfill}{rgb}{0.800000,0.800000,0.800000}%
\pgfsetfillcolor{currentfill}%
\pgfsetlinewidth{1.505625pt}%
\definecolor{currentstroke}{rgb}{0.800000,0.800000,0.800000}%
\pgfsetstrokecolor{currentstroke}%
\pgfsetdash{}{0pt}%
\pgfsys@defobject{currentmarker}{\pgfqpoint{0.000000in}{-0.069444in}}{\pgfqpoint{0.000000in}{0.000000in}}{%
\pgfpathmoveto{\pgfqpoint{0.000000in}{0.000000in}}%
\pgfpathlineto{\pgfqpoint{0.000000in}{-0.069444in}}%
\pgfusepath{stroke,fill}%
}%
\begin{pgfscope}%
\pgfsys@transformshift{5.710059in}{0.469906in}%
\pgfsys@useobject{currentmarker}{}%
\end{pgfscope}%
\end{pgfscope}%
\begin{pgfscope}%
\definecolor{textcolor}{rgb}{0.000000,0.000000,0.000000}%
\pgfsetstrokecolor{textcolor}%
\pgfsetfillcolor{textcolor}%
\pgftext[x=5.710059in,y=0.351851in,,top]{\color{textcolor}{\rmfamily\fontsize{12.000000}{14.400000}\selectfont\catcode`\^=\active\def^{\ifmmode\sp\else\^{}\fi}\catcode`\%=\active\def
\end{pgfscope}%
\begin{pgfscope}%
\pgfsetbuttcap%
\pgfsetroundjoin%
\definecolor{currentfill}{rgb}{0.800000,0.800000,0.800000}%
\pgfsetfillcolor{currentfill}%
\pgfsetlinewidth{1.505625pt}%
\definecolor{currentstroke}{rgb}{0.800000,0.800000,0.800000}%
\pgfsetstrokecolor{currentstroke}%
\pgfsetdash{}{0pt}%
\pgfsys@defobject{currentmarker}{\pgfqpoint{0.000000in}{-0.069444in}}{\pgfqpoint{0.000000in}{0.000000in}}{%
\pgfpathmoveto{\pgfqpoint{0.000000in}{0.000000in}}%
\pgfpathlineto{\pgfqpoint{0.000000in}{-0.069444in}}%
\pgfusepath{stroke,fill}%
}%
\begin{pgfscope}%
\pgfsys@transformshift{6.152796in}{0.469906in}%
\pgfsys@useobject{currentmarker}{}%
\end{pgfscope}%
\end{pgfscope}%
\begin{pgfscope}%
\definecolor{textcolor}{rgb}{0.000000,0.000000,0.000000}%
\pgfsetstrokecolor{textcolor}%
\pgfsetfillcolor{textcolor}%
\pgftext[x=6.152796in,y=0.351851in,,top]{\color{textcolor}{\rmfamily\fontsize{12.000000}{14.400000}\selectfont\catcode`\^=\active\def^{\ifmmode\sp\else\^{}\fi}\catcode`\%=\active\def
\end{pgfscope}%
\begin{pgfscope}%
\pgfsetbuttcap%
\pgfsetroundjoin%
\definecolor{currentfill}{rgb}{0.800000,0.800000,0.800000}%
\pgfsetfillcolor{currentfill}%
\pgfsetlinewidth{1.505625pt}%
\definecolor{currentstroke}{rgb}{0.800000,0.800000,0.800000}%
\pgfsetstrokecolor{currentstroke}%
\pgfsetdash{}{0pt}%
\pgfsys@defobject{currentmarker}{\pgfqpoint{0.000000in}{-0.069444in}}{\pgfqpoint{0.000000in}{0.000000in}}{%
\pgfpathmoveto{\pgfqpoint{0.000000in}{0.000000in}}%
\pgfpathlineto{\pgfqpoint{0.000000in}{-0.069444in}}%
\pgfusepath{stroke,fill}%
}%
\begin{pgfscope}%
\pgfsys@transformshift{6.595533in}{0.469906in}%
\pgfsys@useobject{currentmarker}{}%
\end{pgfscope}%
\end{pgfscope}%
\begin{pgfscope}%
\definecolor{textcolor}{rgb}{0.000000,0.000000,0.000000}%
\pgfsetstrokecolor{textcolor}%
\pgfsetfillcolor{textcolor}%
\pgftext[x=6.595533in,y=0.351851in,,top]{\color{textcolor}{\rmfamily\fontsize{12.000000}{14.400000}\selectfont\catcode`\^=\active\def^{\ifmmode\sp\else\^{}\fi}\catcode`\%=\active\def
\end{pgfscope}%
\begin{pgfscope}%
\pgfsetbuttcap%
\pgfsetroundjoin%
\definecolor{currentfill}{rgb}{0.800000,0.800000,0.800000}%
\pgfsetfillcolor{currentfill}%
\pgfsetlinewidth{1.505625pt}%
\definecolor{currentstroke}{rgb}{0.800000,0.800000,0.800000}%
\pgfsetstrokecolor{currentstroke}%
\pgfsetdash{}{0pt}%
\pgfsys@defobject{currentmarker}{\pgfqpoint{0.000000in}{-0.069444in}}{\pgfqpoint{0.000000in}{0.000000in}}{%
\pgfpathmoveto{\pgfqpoint{0.000000in}{0.000000in}}%
\pgfpathlineto{\pgfqpoint{0.000000in}{-0.069444in}}%
\pgfusepath{stroke,fill}%
}%
\begin{pgfscope}%
\pgfsys@transformshift{7.038270in}{0.469906in}%
\pgfsys@useobject{currentmarker}{}%
\end{pgfscope}%
\end{pgfscope}%
\begin{pgfscope}%
\definecolor{textcolor}{rgb}{0.000000,0.000000,0.000000}%
\pgfsetstrokecolor{textcolor}%
\pgfsetfillcolor{textcolor}%
\pgftext[x=7.038270in,y=0.351851in,,top]{\color{textcolor}{\rmfamily\fontsize{12.000000}{14.400000}\selectfont\catcode`\^=\active\def^{\ifmmode\sp\else\^{}\fi}\catcode`\%=\active\def
\end{pgfscope}%
\begin{pgfscope}%
\definecolor{textcolor}{rgb}{0.000000,0.000000,0.000000}%
\pgfsetstrokecolor{textcolor}%
\pgfsetfillcolor{textcolor}%
\pgftext[x=5.045953in,y=0.148148in,,top]{\color{textcolor}{\rmfamily\fontsize{12.000000}{14.400000}\selectfont\catcode`\^=\active\def^{\ifmmode\sp\else\^{}\fi}\catcode`\%=\active\def
\end{pgfscope}%
\begin{pgfscope}%
\pgfpathrectangle{\pgfqpoint{3.053637in}{0.469906in}}{\pgfqpoint{3.984633in}{2.557786in}}%
\pgfusepath{clip}%
\pgfsetrectcap%
\pgfsetroundjoin%
\pgfsetlinewidth{1.003750pt}%
\definecolor{currentstroke}{rgb}{0.827451,0.827451,0.827451}%
\pgfsetstrokecolor{currentstroke}%
\pgfsetdash{}{0pt}%
\pgfpathmoveto{\pgfqpoint{3.053637in}{1.084038in}}%
\pgfpathlineto{\pgfqpoint{7.038270in}{1.084038in}}%
\pgfusepath{stroke}%
\end{pgfscope}%
\begin{pgfscope}%
\pgfsetbuttcap%
\pgfsetroundjoin%
\definecolor{currentfill}{rgb}{0.800000,0.800000,0.800000}%
\pgfsetfillcolor{currentfill}%
\pgfsetlinewidth{1.505625pt}%
\definecolor{currentstroke}{rgb}{0.800000,0.800000,0.800000}%
\pgfsetstrokecolor{currentstroke}%
\pgfsetdash{}{0pt}%
\pgfsys@defobject{currentmarker}{\pgfqpoint{-0.069444in}{0.000000in}}{\pgfqpoint{-0.000000in}{0.000000in}}{%
\pgfpathmoveto{\pgfqpoint{-0.000000in}{0.000000in}}%
\pgfpathlineto{\pgfqpoint{-0.069444in}{0.000000in}}%
\pgfusepath{stroke,fill}%
}%
\begin{pgfscope}%
\pgfsys@transformshift{3.053637in}{1.084038in}%
\pgfsys@useobject{currentmarker}{}%
\end{pgfscope}%
\end{pgfscope}%
\begin{pgfscope}%
\definecolor{textcolor}{rgb}{0.000000,0.000000,0.000000}%
\pgfsetstrokecolor{textcolor}%
\pgfsetfillcolor{textcolor}%
\pgftext[x=2.614593in, y=1.026168in, left, base]{\color{textcolor}{\rmfamily\fontsize{12.000000}{14.400000}\selectfont\catcode`\^=\active\def^{\ifmmode\sp\else\^{}\fi}\catcode`\%=\active\def
\end{pgfscope}%
\begin{pgfscope}%
\pgfpathrectangle{\pgfqpoint{3.053637in}{0.469906in}}{\pgfqpoint{3.984633in}{2.557786in}}%
\pgfusepath{clip}%
\pgfsetrectcap%
\pgfsetroundjoin%
\pgfsetlinewidth{1.003750pt}%
\definecolor{currentstroke}{rgb}{0.827451,0.827451,0.827451}%
\pgfsetstrokecolor{currentstroke}%
\pgfsetdash{}{0pt}%
\pgfpathmoveto{\pgfqpoint{3.053637in}{2.914360in}}%
\pgfpathlineto{\pgfqpoint{7.038270in}{2.914360in}}%
\pgfusepath{stroke}%
\end{pgfscope}%
\begin{pgfscope}%
\pgfsetbuttcap%
\pgfsetroundjoin%
\definecolor{currentfill}{rgb}{0.800000,0.800000,0.800000}%
\pgfsetfillcolor{currentfill}%
\pgfsetlinewidth{1.505625pt}%
\definecolor{currentstroke}{rgb}{0.800000,0.800000,0.800000}%
\pgfsetstrokecolor{currentstroke}%
\pgfsetdash{}{0pt}%
\pgfsys@defobject{currentmarker}{\pgfqpoint{-0.069444in}{0.000000in}}{\pgfqpoint{-0.000000in}{0.000000in}}{%
\pgfpathmoveto{\pgfqpoint{-0.000000in}{0.000000in}}%
\pgfpathlineto{\pgfqpoint{-0.069444in}{0.000000in}}%
\pgfusepath{stroke,fill}%
}%
\begin{pgfscope}%
\pgfsys@transformshift{3.053637in}{2.914360in}%
\pgfsys@useobject{currentmarker}{}%
\end{pgfscope}%
\end{pgfscope}%
\begin{pgfscope}%
\definecolor{textcolor}{rgb}{0.000000,0.000000,0.000000}%
\pgfsetstrokecolor{textcolor}%
\pgfsetfillcolor{textcolor}%
\pgftext[x=2.706415in, y=2.856490in, left, base]{\color{textcolor}{\rmfamily\fontsize{12.000000}{14.400000}\selectfont\catcode`\^=\active\def^{\ifmmode\sp\else\^{}\fi}\catcode`\%=\active\def
\end{pgfscope}%
\begin{pgfscope}%
\pgfsetbuttcap%
\pgfsetroundjoin%
\definecolor{currentfill}{rgb}{0.800000,0.800000,0.800000}%
\pgfsetfillcolor{currentfill}%
\pgfsetlinewidth{1.003750pt}%
\definecolor{currentstroke}{rgb}{0.800000,0.800000,0.800000}%
\pgfsetstrokecolor{currentstroke}%
\pgfsetdash{}{0pt}%
\pgfsys@defobject{currentmarker}{\pgfqpoint{-0.041667in}{0.000000in}}{\pgfqpoint{-0.000000in}{0.000000in}}{%
\pgfpathmoveto{\pgfqpoint{-0.000000in}{0.000000in}}%
\pgfpathlineto{\pgfqpoint{-0.041667in}{0.000000in}}%
\pgfusepath{stroke,fill}%
}%
\begin{pgfscope}%
\pgfsys@transformshift{3.053637in}{0.533056in}%
\pgfsys@useobject{currentmarker}{}%
\end{pgfscope}%
\end{pgfscope}%
\begin{pgfscope}%
\pgfsetbuttcap%
\pgfsetroundjoin%
\definecolor{currentfill}{rgb}{0.800000,0.800000,0.800000}%
\pgfsetfillcolor{currentfill}%
\pgfsetlinewidth{1.003750pt}%
\definecolor{currentstroke}{rgb}{0.800000,0.800000,0.800000}%
\pgfsetstrokecolor{currentstroke}%
\pgfsetdash{}{0pt}%
\pgfsys@defobject{currentmarker}{\pgfqpoint{-0.041667in}{0.000000in}}{\pgfqpoint{-0.000000in}{0.000000in}}{%
\pgfpathmoveto{\pgfqpoint{-0.000000in}{0.000000in}}%
\pgfpathlineto{\pgfqpoint{-0.041667in}{0.000000in}}%
\pgfusepath{stroke,fill}%
}%
\begin{pgfscope}%
\pgfsys@transformshift{3.053637in}{0.677983in}%
\pgfsys@useobject{currentmarker}{}%
\end{pgfscope}%
\end{pgfscope}%
\begin{pgfscope}%
\pgfsetbuttcap%
\pgfsetroundjoin%
\definecolor{currentfill}{rgb}{0.800000,0.800000,0.800000}%
\pgfsetfillcolor{currentfill}%
\pgfsetlinewidth{1.003750pt}%
\definecolor{currentstroke}{rgb}{0.800000,0.800000,0.800000}%
\pgfsetstrokecolor{currentstroke}%
\pgfsetdash{}{0pt}%
\pgfsys@defobject{currentmarker}{\pgfqpoint{-0.041667in}{0.000000in}}{\pgfqpoint{-0.000000in}{0.000000in}}{%
\pgfpathmoveto{\pgfqpoint{-0.000000in}{0.000000in}}%
\pgfpathlineto{\pgfqpoint{-0.041667in}{0.000000in}}%
\pgfusepath{stroke,fill}%
}%
\begin{pgfscope}%
\pgfsys@transformshift{3.053637in}{0.800517in}%
\pgfsys@useobject{currentmarker}{}%
\end{pgfscope}%
\end{pgfscope}%
\begin{pgfscope}%
\pgfsetbuttcap%
\pgfsetroundjoin%
\definecolor{currentfill}{rgb}{0.800000,0.800000,0.800000}%
\pgfsetfillcolor{currentfill}%
\pgfsetlinewidth{1.003750pt}%
\definecolor{currentstroke}{rgb}{0.800000,0.800000,0.800000}%
\pgfsetstrokecolor{currentstroke}%
\pgfsetdash{}{0pt}%
\pgfsys@defobject{currentmarker}{\pgfqpoint{-0.041667in}{0.000000in}}{\pgfqpoint{-0.000000in}{0.000000in}}{%
\pgfpathmoveto{\pgfqpoint{-0.000000in}{0.000000in}}%
\pgfpathlineto{\pgfqpoint{-0.041667in}{0.000000in}}%
\pgfusepath{stroke,fill}%
}%
\begin{pgfscope}%
\pgfsys@transformshift{3.053637in}{0.906661in}%
\pgfsys@useobject{currentmarker}{}%
\end{pgfscope}%
\end{pgfscope}%
\begin{pgfscope}%
\pgfsetbuttcap%
\pgfsetroundjoin%
\definecolor{currentfill}{rgb}{0.800000,0.800000,0.800000}%
\pgfsetfillcolor{currentfill}%
\pgfsetlinewidth{1.003750pt}%
\definecolor{currentstroke}{rgb}{0.800000,0.800000,0.800000}%
\pgfsetstrokecolor{currentstroke}%
\pgfsetdash{}{0pt}%
\pgfsys@defobject{currentmarker}{\pgfqpoint{-0.041667in}{0.000000in}}{\pgfqpoint{-0.000000in}{0.000000in}}{%
\pgfpathmoveto{\pgfqpoint{-0.000000in}{0.000000in}}%
\pgfpathlineto{\pgfqpoint{-0.041667in}{0.000000in}}%
\pgfusepath{stroke,fill}%
}%
\begin{pgfscope}%
\pgfsys@transformshift{3.053637in}{1.000287in}%
\pgfsys@useobject{currentmarker}{}%
\end{pgfscope}%
\end{pgfscope}%
\begin{pgfscope}%
\pgfsetbuttcap%
\pgfsetroundjoin%
\definecolor{currentfill}{rgb}{0.800000,0.800000,0.800000}%
\pgfsetfillcolor{currentfill}%
\pgfsetlinewidth{1.003750pt}%
\definecolor{currentstroke}{rgb}{0.800000,0.800000,0.800000}%
\pgfsetstrokecolor{currentstroke}%
\pgfsetdash{}{0pt}%
\pgfsys@defobject{currentmarker}{\pgfqpoint{-0.041667in}{0.000000in}}{\pgfqpoint{-0.000000in}{0.000000in}}{%
\pgfpathmoveto{\pgfqpoint{-0.000000in}{0.000000in}}%
\pgfpathlineto{\pgfqpoint{-0.041667in}{0.000000in}}%
\pgfusepath{stroke,fill}%
}%
\begin{pgfscope}%
\pgfsys@transformshift{3.053637in}{1.635020in}%
\pgfsys@useobject{currentmarker}{}%
\end{pgfscope}%
\end{pgfscope}%
\begin{pgfscope}%
\pgfsetbuttcap%
\pgfsetroundjoin%
\definecolor{currentfill}{rgb}{0.800000,0.800000,0.800000}%
\pgfsetfillcolor{currentfill}%
\pgfsetlinewidth{1.003750pt}%
\definecolor{currentstroke}{rgb}{0.800000,0.800000,0.800000}%
\pgfsetstrokecolor{currentstroke}%
\pgfsetdash{}{0pt}%
\pgfsys@defobject{currentmarker}{\pgfqpoint{-0.041667in}{0.000000in}}{\pgfqpoint{-0.000000in}{0.000000in}}{%
\pgfpathmoveto{\pgfqpoint{-0.000000in}{0.000000in}}%
\pgfpathlineto{\pgfqpoint{-0.041667in}{0.000000in}}%
\pgfusepath{stroke,fill}%
}%
\begin{pgfscope}%
\pgfsys@transformshift{3.053637in}{1.957324in}%
\pgfsys@useobject{currentmarker}{}%
\end{pgfscope}%
\end{pgfscope}%
\begin{pgfscope}%
\pgfsetbuttcap%
\pgfsetroundjoin%
\definecolor{currentfill}{rgb}{0.800000,0.800000,0.800000}%
\pgfsetfillcolor{currentfill}%
\pgfsetlinewidth{1.003750pt}%
\definecolor{currentstroke}{rgb}{0.800000,0.800000,0.800000}%
\pgfsetstrokecolor{currentstroke}%
\pgfsetdash{}{0pt}%
\pgfsys@defobject{currentmarker}{\pgfqpoint{-0.041667in}{0.000000in}}{\pgfqpoint{-0.000000in}{0.000000in}}{%
\pgfpathmoveto{\pgfqpoint{-0.000000in}{0.000000in}}%
\pgfpathlineto{\pgfqpoint{-0.041667in}{0.000000in}}%
\pgfusepath{stroke,fill}%
}%
\begin{pgfscope}%
\pgfsys@transformshift{3.053637in}{2.186002in}%
\pgfsys@useobject{currentmarker}{}%
\end{pgfscope}%
\end{pgfscope}%
\begin{pgfscope}%
\pgfsetbuttcap%
\pgfsetroundjoin%
\definecolor{currentfill}{rgb}{0.800000,0.800000,0.800000}%
\pgfsetfillcolor{currentfill}%
\pgfsetlinewidth{1.003750pt}%
\definecolor{currentstroke}{rgb}{0.800000,0.800000,0.800000}%
\pgfsetstrokecolor{currentstroke}%
\pgfsetdash{}{0pt}%
\pgfsys@defobject{currentmarker}{\pgfqpoint{-0.041667in}{0.000000in}}{\pgfqpoint{-0.000000in}{0.000000in}}{%
\pgfpathmoveto{\pgfqpoint{-0.000000in}{0.000000in}}%
\pgfpathlineto{\pgfqpoint{-0.041667in}{0.000000in}}%
\pgfusepath{stroke,fill}%
}%
\begin{pgfscope}%
\pgfsys@transformshift{3.053637in}{2.363378in}%
\pgfsys@useobject{currentmarker}{}%
\end{pgfscope}%
\end{pgfscope}%
\begin{pgfscope}%
\pgfsetbuttcap%
\pgfsetroundjoin%
\definecolor{currentfill}{rgb}{0.800000,0.800000,0.800000}%
\pgfsetfillcolor{currentfill}%
\pgfsetlinewidth{1.003750pt}%
\definecolor{currentstroke}{rgb}{0.800000,0.800000,0.800000}%
\pgfsetstrokecolor{currentstroke}%
\pgfsetdash{}{0pt}%
\pgfsys@defobject{currentmarker}{\pgfqpoint{-0.041667in}{0.000000in}}{\pgfqpoint{-0.000000in}{0.000000in}}{%
\pgfpathmoveto{\pgfqpoint{-0.000000in}{0.000000in}}%
\pgfpathlineto{\pgfqpoint{-0.041667in}{0.000000in}}%
\pgfusepath{stroke,fill}%
}%
\begin{pgfscope}%
\pgfsys@transformshift{3.053637in}{2.508306in}%
\pgfsys@useobject{currentmarker}{}%
\end{pgfscope}%
\end{pgfscope}%
\begin{pgfscope}%
\pgfsetbuttcap%
\pgfsetroundjoin%
\definecolor{currentfill}{rgb}{0.800000,0.800000,0.800000}%
\pgfsetfillcolor{currentfill}%
\pgfsetlinewidth{1.003750pt}%
\definecolor{currentstroke}{rgb}{0.800000,0.800000,0.800000}%
\pgfsetstrokecolor{currentstroke}%
\pgfsetdash{}{0pt}%
\pgfsys@defobject{currentmarker}{\pgfqpoint{-0.041667in}{0.000000in}}{\pgfqpoint{-0.000000in}{0.000000in}}{%
\pgfpathmoveto{\pgfqpoint{-0.000000in}{0.000000in}}%
\pgfpathlineto{\pgfqpoint{-0.041667in}{0.000000in}}%
\pgfusepath{stroke,fill}%
}%
\begin{pgfscope}%
\pgfsys@transformshift{3.053637in}{2.630840in}%
\pgfsys@useobject{currentmarker}{}%
\end{pgfscope}%
\end{pgfscope}%
\begin{pgfscope}%
\pgfsetbuttcap%
\pgfsetroundjoin%
\definecolor{currentfill}{rgb}{0.800000,0.800000,0.800000}%
\pgfsetfillcolor{currentfill}%
\pgfsetlinewidth{1.003750pt}%
\definecolor{currentstroke}{rgb}{0.800000,0.800000,0.800000}%
\pgfsetstrokecolor{currentstroke}%
\pgfsetdash{}{0pt}%
\pgfsys@defobject{currentmarker}{\pgfqpoint{-0.041667in}{0.000000in}}{\pgfqpoint{-0.000000in}{0.000000in}}{%
\pgfpathmoveto{\pgfqpoint{-0.000000in}{0.000000in}}%
\pgfpathlineto{\pgfqpoint{-0.041667in}{0.000000in}}%
\pgfusepath{stroke,fill}%
}%
\begin{pgfscope}%
\pgfsys@transformshift{3.053637in}{2.736984in}%
\pgfsys@useobject{currentmarker}{}%
\end{pgfscope}%
\end{pgfscope}%
\begin{pgfscope}%
\pgfsetbuttcap%
\pgfsetroundjoin%
\definecolor{currentfill}{rgb}{0.800000,0.800000,0.800000}%
\pgfsetfillcolor{currentfill}%
\pgfsetlinewidth{1.003750pt}%
\definecolor{currentstroke}{rgb}{0.800000,0.800000,0.800000}%
\pgfsetstrokecolor{currentstroke}%
\pgfsetdash{}{0pt}%
\pgfsys@defobject{currentmarker}{\pgfqpoint{-0.041667in}{0.000000in}}{\pgfqpoint{-0.000000in}{0.000000in}}{%
\pgfpathmoveto{\pgfqpoint{-0.000000in}{0.000000in}}%
\pgfpathlineto{\pgfqpoint{-0.041667in}{0.000000in}}%
\pgfusepath{stroke,fill}%
}%
\begin{pgfscope}%
\pgfsys@transformshift{3.053637in}{2.830609in}%
\pgfsys@useobject{currentmarker}{}%
\end{pgfscope}%
\end{pgfscope}%
\begin{pgfscope}%
\definecolor{textcolor}{rgb}{0.000000,0.000000,0.000000}%
\pgfsetstrokecolor{textcolor}%
\pgfsetfillcolor{textcolor}%
\pgftext[x=2.559038in,y=1.748799in,,bottom,rotate=90.000000]{\color{textcolor}{\rmfamily\fontsize{12.000000}{14.400000}\selectfont\catcode`\^=\active\def^{\ifmmode\sp\else\^{}\fi}\catcode`\%=\active\def
\end{pgfscope}%
\begin{pgfscope}%
\pgfsetrectcap%
\pgfsetmiterjoin%
\pgfsetlinewidth{1.505625pt}%
\definecolor{currentstroke}{rgb}{0.800000,0.800000,0.800000}%
\pgfsetstrokecolor{currentstroke}%
\pgfsetdash{}{0pt}%
\pgfpathmoveto{\pgfqpoint{3.053637in}{0.469906in}}%
\pgfpathlineto{\pgfqpoint{3.053637in}{3.027692in}}%
\pgfusepath{stroke}%
\end{pgfscope}%
\begin{pgfscope}%
\pgfsetrectcap%
\pgfsetmiterjoin%
\pgfsetlinewidth{1.505625pt}%
\definecolor{currentstroke}{rgb}{0.800000,0.800000,0.800000}%
\pgfsetstrokecolor{currentstroke}%
\pgfsetdash{}{0pt}%
\pgfpathmoveto{\pgfqpoint{7.038270in}{0.469906in}}%
\pgfpathlineto{\pgfqpoint{7.038270in}{3.027692in}}%
\pgfusepath{stroke}%
\end{pgfscope}%
\begin{pgfscope}%
\pgfsetrectcap%
\pgfsetmiterjoin%
\pgfsetlinewidth{1.505625pt}%
\definecolor{currentstroke}{rgb}{0.800000,0.800000,0.800000}%
\pgfsetstrokecolor{currentstroke}%
\pgfsetdash{}{0pt}%
\pgfpathmoveto{\pgfqpoint{3.053637in}{0.469906in}}%
\pgfpathlineto{\pgfqpoint{7.038270in}{0.469906in}}%
\pgfusepath{stroke}%
\end{pgfscope}%
\begin{pgfscope}%
\pgfsetrectcap%
\pgfsetmiterjoin%
\pgfsetlinewidth{1.505625pt}%
\definecolor{currentstroke}{rgb}{0.800000,0.800000,0.800000}%
\pgfsetstrokecolor{currentstroke}%
\pgfsetdash{}{0pt}%
\pgfpathmoveto{\pgfqpoint{3.053637in}{3.027692in}}%
\pgfpathlineto{\pgfqpoint{7.038270in}{3.027692in}}%
\pgfusepath{stroke}%
\end{pgfscope}%
\begin{pgfscope}%
\definecolor{textcolor}{rgb}{0.000000,0.000000,0.000000}%
\pgfsetstrokecolor{textcolor}%
\pgfsetfillcolor{textcolor}%
\pgftext[x=5.045953in,y=3.166581in,,base]{\color{textcolor}{\rmfamily\fontsize{14.000000}{16.800000}\selectfont\catcode`\^=\active\def^{\ifmmode\sp\else\^{}\fi}\catcode`\%=\active\def
\end{pgfscope}%
\begin{pgfscope}%
\pgfsetrectcap%
\pgfsetroundjoin%
\pgfsetlinewidth{2.007500pt}%
\definecolor{currentstroke}{rgb}{0.494118,0.650980,0.878431}%
\pgfsetstrokecolor{currentstroke}%
\pgfsetstrokeopacity{0.600000}%
\pgfsetdash{}{0pt}%
\pgfpathmoveto{\pgfqpoint{3.053637in}{2.911429in}}%
\pgfpathlineto{\pgfqpoint{3.275005in}{2.868179in}}%
\pgfpathlineto{\pgfqpoint{3.496374in}{2.730864in}}%
\pgfpathlineto{\pgfqpoint{3.717742in}{2.556611in}}%
\pgfpathlineto{\pgfqpoint{3.939111in}{2.401694in}}%
\pgfpathlineto{\pgfqpoint{4.160479in}{2.184527in}}%
\pgfpathlineto{\pgfqpoint{4.381848in}{1.994302in}}%
\pgfpathlineto{\pgfqpoint{4.603216in}{1.803414in}}%
\pgfpathlineto{\pgfqpoint{4.824585in}{1.598231in}}%
\pgfpathlineto{\pgfqpoint{5.045953in}{1.587394in}}%
\pgfpathlineto{\pgfqpoint{5.267322in}{1.369571in}}%
\pgfpathlineto{\pgfqpoint{5.488690in}{1.233665in}}%
\pgfpathlineto{\pgfqpoint{5.710059in}{1.220802in}}%
\pgfpathlineto{\pgfqpoint{5.931427in}{0.979064in}}%
\pgfpathlineto{\pgfqpoint{6.152796in}{0.798900in}}%
\pgfpathlineto{\pgfqpoint{6.374164in}{0.586169in}}%
\pgfpathlineto{\pgfqpoint{6.595533in}{0.715625in}}%
\pgfpathlineto{\pgfqpoint{6.816901in}{0.670598in}}%
\pgfpathlineto{\pgfqpoint{7.038270in}{0.726111in}}%
\pgfusepath{stroke}%
\end{pgfscope}%
\begin{pgfscope}%
\pgfsetbuttcap%
\pgfsetbeveljoin%
\definecolor{currentfill}{rgb}{0.494118,0.650980,0.878431}%
\pgfsetfillcolor{currentfill}%
\pgfsetlinewidth{1.003750pt}%
\definecolor{currentstroke}{rgb}{0.494118,0.650980,0.878431}%
\pgfsetstrokecolor{currentstroke}%
\pgfsetdash{}{0pt}%
\pgfsys@defobject{currentmarker}{\pgfqpoint{-0.033023in}{-0.028091in}}{\pgfqpoint{0.033023in}{0.034722in}}{%
\pgfpathmoveto{\pgfqpoint{0.000000in}{0.034722in}}%
\pgfpathlineto{\pgfqpoint{-0.007796in}{0.010730in}}%
\pgfpathlineto{\pgfqpoint{-0.033023in}{0.010730in}}%
\pgfpathlineto{\pgfqpoint{-0.012614in}{-0.004098in}}%
\pgfpathlineto{\pgfqpoint{-0.020409in}{-0.028091in}}%
\pgfpathlineto{\pgfqpoint{-0.000000in}{-0.013263in}}%
\pgfpathlineto{\pgfqpoint{0.020409in}{-0.028091in}}%
\pgfpathlineto{\pgfqpoint{0.012614in}{-0.004098in}}%
\pgfpathlineto{\pgfqpoint{0.033023in}{0.010730in}}%
\pgfpathlineto{\pgfqpoint{0.007796in}{0.010730in}}%
\pgfpathlineto{\pgfqpoint{0.000000in}{0.034722in}}%
\pgfpathclose%
\pgfusepath{stroke,fill}%
}%
\begin{pgfscope}%
\pgfsys@transformshift{3.053637in}{2.911429in}%
\pgfsys@useobject{currentmarker}{}%
\end{pgfscope}%
\begin{pgfscope}%
\pgfsys@transformshift{3.275005in}{2.868179in}%
\pgfsys@useobject{currentmarker}{}%
\end{pgfscope}%
\begin{pgfscope}%
\pgfsys@transformshift{3.496374in}{2.730864in}%
\pgfsys@useobject{currentmarker}{}%
\end{pgfscope}%
\begin{pgfscope}%
\pgfsys@transformshift{3.717742in}{2.556611in}%
\pgfsys@useobject{currentmarker}{}%
\end{pgfscope}%
\begin{pgfscope}%
\pgfsys@transformshift{3.939111in}{2.401694in}%
\pgfsys@useobject{currentmarker}{}%
\end{pgfscope}%
\begin{pgfscope}%
\pgfsys@transformshift{4.160479in}{2.184527in}%
\pgfsys@useobject{currentmarker}{}%
\end{pgfscope}%
\begin{pgfscope}%
\pgfsys@transformshift{4.381848in}{1.994302in}%
\pgfsys@useobject{currentmarker}{}%
\end{pgfscope}%
\begin{pgfscope}%
\pgfsys@transformshift{4.603216in}{1.803414in}%
\pgfsys@useobject{currentmarker}{}%
\end{pgfscope}%
\begin{pgfscope}%
\pgfsys@transformshift{4.824585in}{1.598231in}%
\pgfsys@useobject{currentmarker}{}%
\end{pgfscope}%
\begin{pgfscope}%
\pgfsys@transformshift{5.045953in}{1.587394in}%
\pgfsys@useobject{currentmarker}{}%
\end{pgfscope}%
\begin{pgfscope}%
\pgfsys@transformshift{5.267322in}{1.369571in}%
\pgfsys@useobject{currentmarker}{}%
\end{pgfscope}%
\begin{pgfscope}%
\pgfsys@transformshift{5.488690in}{1.233665in}%
\pgfsys@useobject{currentmarker}{}%
\end{pgfscope}%
\begin{pgfscope}%
\pgfsys@transformshift{5.710059in}{1.220802in}%
\pgfsys@useobject{currentmarker}{}%
\end{pgfscope}%
\begin{pgfscope}%
\pgfsys@transformshift{5.931427in}{0.979064in}%
\pgfsys@useobject{currentmarker}{}%
\end{pgfscope}%
\begin{pgfscope}%
\pgfsys@transformshift{6.152796in}{0.798900in}%
\pgfsys@useobject{currentmarker}{}%
\end{pgfscope}%
\begin{pgfscope}%
\pgfsys@transformshift{6.374164in}{0.586169in}%
\pgfsys@useobject{currentmarker}{}%
\end{pgfscope}%
\begin{pgfscope}%
\pgfsys@transformshift{6.595533in}{0.715625in}%
\pgfsys@useobject{currentmarker}{}%
\end{pgfscope}%
\begin{pgfscope}%
\pgfsys@transformshift{6.816901in}{0.670598in}%
\pgfsys@useobject{currentmarker}{}%
\end{pgfscope}%
\begin{pgfscope}%
\pgfsys@transformshift{7.038270in}{0.726111in}%
\pgfsys@useobject{currentmarker}{}%
\end{pgfscope}%
\end{pgfscope}%
\begin{pgfscope}%
\pgfsetrectcap%
\pgfsetroundjoin%
\pgfsetlinewidth{2.007500pt}%
\definecolor{currentstroke}{rgb}{1.000000,0.400000,0.701961}%
\pgfsetstrokecolor{currentstroke}%
\pgfsetstrokeopacity{0.600000}%
\pgfsetdash{}{0pt}%
\pgfpathmoveto{\pgfqpoint{3.053637in}{2.911429in}}%
\pgfpathlineto{\pgfqpoint{3.275005in}{2.867145in}}%
\pgfpathlineto{\pgfqpoint{3.496374in}{2.732092in}}%
\pgfpathlineto{\pgfqpoint{3.717742in}{2.555078in}}%
\pgfpathlineto{\pgfqpoint{3.939111in}{2.401694in}}%
\pgfpathlineto{\pgfqpoint{4.160479in}{2.172125in}}%
\pgfpathlineto{\pgfqpoint{4.381848in}{1.994302in}}%
\pgfpathlineto{\pgfqpoint{4.603216in}{1.795344in}}%
\pgfpathlineto{\pgfqpoint{4.824585in}{1.603444in}}%
\pgfpathlineto{\pgfqpoint{5.045953in}{1.582042in}}%
\pgfpathlineto{\pgfqpoint{5.267322in}{1.383517in}}%
\pgfpathlineto{\pgfqpoint{5.488690in}{1.241988in}}%
\pgfpathlineto{\pgfqpoint{5.710059in}{1.220802in}}%
\pgfpathlineto{\pgfqpoint{5.931427in}{0.955334in}}%
\pgfpathlineto{\pgfqpoint{6.152796in}{0.798900in}}%
\pgfpathlineto{\pgfqpoint{6.374164in}{0.642303in}}%
\pgfpathlineto{\pgfqpoint{6.595533in}{0.715625in}}%
\pgfpathlineto{\pgfqpoint{6.816901in}{0.634460in}}%
\pgfpathlineto{\pgfqpoint{7.038270in}{0.726111in}}%
\pgfusepath{stroke}%
\end{pgfscope}%
\begin{pgfscope}%
\pgfsetbuttcap%
\pgfsetbeveljoin%
\definecolor{currentfill}{rgb}{1.000000,0.400000,0.701961}%
\pgfsetfillcolor{currentfill}%
\pgfsetlinewidth{1.003750pt}%
\definecolor{currentstroke}{rgb}{1.000000,0.400000,0.701961}%
\pgfsetstrokecolor{currentstroke}%
\pgfsetdash{}{0pt}%
\pgfsys@defobject{currentmarker}{\pgfqpoint{-0.033023in}{-0.028091in}}{\pgfqpoint{0.033023in}{0.034722in}}{%
\pgfpathmoveto{\pgfqpoint{0.000000in}{0.034722in}}%
\pgfpathlineto{\pgfqpoint{-0.007796in}{0.010730in}}%
\pgfpathlineto{\pgfqpoint{-0.033023in}{0.010730in}}%
\pgfpathlineto{\pgfqpoint{-0.012614in}{-0.004098in}}%
\pgfpathlineto{\pgfqpoint{-0.020409in}{-0.028091in}}%
\pgfpathlineto{\pgfqpoint{-0.000000in}{-0.013263in}}%
\pgfpathlineto{\pgfqpoint{0.020409in}{-0.028091in}}%
\pgfpathlineto{\pgfqpoint{0.012614in}{-0.004098in}}%
\pgfpathlineto{\pgfqpoint{0.033023in}{0.010730in}}%
\pgfpathlineto{\pgfqpoint{0.007796in}{0.010730in}}%
\pgfpathlineto{\pgfqpoint{0.000000in}{0.034722in}}%
\pgfpathclose%
\pgfusepath{stroke,fill}%
}%
\begin{pgfscope}%
\pgfsys@transformshift{3.053637in}{2.911429in}%
\pgfsys@useobject{currentmarker}{}%
\end{pgfscope}%
\begin{pgfscope}%
\pgfsys@transformshift{3.275005in}{2.867145in}%
\pgfsys@useobject{currentmarker}{}%
\end{pgfscope}%
\begin{pgfscope}%
\pgfsys@transformshift{3.496374in}{2.732092in}%
\pgfsys@useobject{currentmarker}{}%
\end{pgfscope}%
\begin{pgfscope}%
\pgfsys@transformshift{3.717742in}{2.555078in}%
\pgfsys@useobject{currentmarker}{}%
\end{pgfscope}%
\begin{pgfscope}%
\pgfsys@transformshift{3.939111in}{2.401694in}%
\pgfsys@useobject{currentmarker}{}%
\end{pgfscope}%
\begin{pgfscope}%
\pgfsys@transformshift{4.160479in}{2.172125in}%
\pgfsys@useobject{currentmarker}{}%
\end{pgfscope}%
\begin{pgfscope}%
\pgfsys@transformshift{4.381848in}{1.994302in}%
\pgfsys@useobject{currentmarker}{}%
\end{pgfscope}%
\begin{pgfscope}%
\pgfsys@transformshift{4.603216in}{1.795344in}%
\pgfsys@useobject{currentmarker}{}%
\end{pgfscope}%
\begin{pgfscope}%
\pgfsys@transformshift{4.824585in}{1.603444in}%
\pgfsys@useobject{currentmarker}{}%
\end{pgfscope}%
\begin{pgfscope}%
\pgfsys@transformshift{5.045953in}{1.582042in}%
\pgfsys@useobject{currentmarker}{}%
\end{pgfscope}%
\begin{pgfscope}%
\pgfsys@transformshift{5.267322in}{1.383517in}%
\pgfsys@useobject{currentmarker}{}%
\end{pgfscope}%
\begin{pgfscope}%
\pgfsys@transformshift{5.488690in}{1.241988in}%
\pgfsys@useobject{currentmarker}{}%
\end{pgfscope}%
\begin{pgfscope}%
\pgfsys@transformshift{5.710059in}{1.220802in}%
\pgfsys@useobject{currentmarker}{}%
\end{pgfscope}%
\begin{pgfscope}%
\pgfsys@transformshift{5.931427in}{0.955334in}%
\pgfsys@useobject{currentmarker}{}%
\end{pgfscope}%
\begin{pgfscope}%
\pgfsys@transformshift{6.152796in}{0.798900in}%
\pgfsys@useobject{currentmarker}{}%
\end{pgfscope}%
\begin{pgfscope}%
\pgfsys@transformshift{6.374164in}{0.642303in}%
\pgfsys@useobject{currentmarker}{}%
\end{pgfscope}%
\begin{pgfscope}%
\pgfsys@transformshift{6.595533in}{0.715625in}%
\pgfsys@useobject{currentmarker}{}%
\end{pgfscope}%
\begin{pgfscope}%
\pgfsys@transformshift{6.816901in}{0.634460in}%
\pgfsys@useobject{currentmarker}{}%
\end{pgfscope}%
\begin{pgfscope}%
\pgfsys@transformshift{7.038270in}{0.726111in}%
\pgfsys@useobject{currentmarker}{}%
\end{pgfscope}%
\end{pgfscope}%
\begin{pgfscope}%
\pgfsetrectcap%
\pgfsetroundjoin%
\pgfsetlinewidth{2.007500pt}%
\definecolor{currentstroke}{rgb}{0.403922,0.670588,0.623529}%
\pgfsetstrokecolor{currentstroke}%
\pgfsetstrokeopacity{0.600000}%
\pgfsetdash{}{0pt}%
\pgfpathmoveto{\pgfqpoint{3.053637in}{2.911429in}}%
\pgfpathlineto{\pgfqpoint{3.275005in}{2.864033in}}%
\pgfpathlineto{\pgfqpoint{3.496374in}{2.735764in}}%
\pgfpathlineto{\pgfqpoint{3.717742in}{2.571781in}}%
\pgfpathlineto{\pgfqpoint{3.939111in}{2.403562in}}%
\pgfpathlineto{\pgfqpoint{4.160479in}{2.203975in}}%
\pgfpathlineto{\pgfqpoint{4.381848in}{2.043047in}}%
\pgfpathlineto{\pgfqpoint{4.603216in}{1.807419in}}%
\pgfpathlineto{\pgfqpoint{4.824585in}{1.658632in}}%
\pgfpathlineto{\pgfqpoint{5.045953in}{1.526432in}}%
\pgfpathlineto{\pgfqpoint{5.267322in}{1.340923in}}%
\pgfpathlineto{\pgfqpoint{5.488690in}{1.208158in}}%
\pgfpathlineto{\pgfqpoint{5.710059in}{1.194737in}}%
\pgfpathlineto{\pgfqpoint{5.931427in}{0.967287in}}%
\pgfpathlineto{\pgfqpoint{6.152796in}{0.895790in}}%
\pgfpathlineto{\pgfqpoint{6.374164in}{0.694733in}}%
\pgfpathlineto{\pgfqpoint{6.595533in}{0.779250in}}%
\pgfpathlineto{\pgfqpoint{6.816901in}{0.652735in}}%
\pgfpathlineto{\pgfqpoint{7.038270in}{0.692281in}}%
\pgfusepath{stroke}%
\end{pgfscope}%
\begin{pgfscope}%
\pgfsetbuttcap%
\pgfsetbeveljoin%
\definecolor{currentfill}{rgb}{0.403922,0.670588,0.623529}%
\pgfsetfillcolor{currentfill}%
\pgfsetlinewidth{1.003750pt}%
\definecolor{currentstroke}{rgb}{0.403922,0.670588,0.623529}%
\pgfsetstrokecolor{currentstroke}%
\pgfsetdash{}{0pt}%
\pgfsys@defobject{currentmarker}{\pgfqpoint{-0.033023in}{-0.028091in}}{\pgfqpoint{0.033023in}{0.034722in}}{%
\pgfpathmoveto{\pgfqpoint{0.000000in}{0.034722in}}%
\pgfpathlineto{\pgfqpoint{-0.007796in}{0.010730in}}%
\pgfpathlineto{\pgfqpoint{-0.033023in}{0.010730in}}%
\pgfpathlineto{\pgfqpoint{-0.012614in}{-0.004098in}}%
\pgfpathlineto{\pgfqpoint{-0.020409in}{-0.028091in}}%
\pgfpathlineto{\pgfqpoint{-0.000000in}{-0.013263in}}%
\pgfpathlineto{\pgfqpoint{0.020409in}{-0.028091in}}%
\pgfpathlineto{\pgfqpoint{0.012614in}{-0.004098in}}%
\pgfpathlineto{\pgfqpoint{0.033023in}{0.010730in}}%
\pgfpathlineto{\pgfqpoint{0.007796in}{0.010730in}}%
\pgfpathlineto{\pgfqpoint{0.000000in}{0.034722in}}%
\pgfpathclose%
\pgfusepath{stroke,fill}%
}%
\begin{pgfscope}%
\pgfsys@transformshift{3.053637in}{2.911429in}%
\pgfsys@useobject{currentmarker}{}%
\end{pgfscope}%
\begin{pgfscope}%
\pgfsys@transformshift{3.275005in}{2.864033in}%
\pgfsys@useobject{currentmarker}{}%
\end{pgfscope}%
\begin{pgfscope}%
\pgfsys@transformshift{3.496374in}{2.735764in}%
\pgfsys@useobject{currentmarker}{}%
\end{pgfscope}%
\begin{pgfscope}%
\pgfsys@transformshift{3.717742in}{2.571781in}%
\pgfsys@useobject{currentmarker}{}%
\end{pgfscope}%
\begin{pgfscope}%
\pgfsys@transformshift{3.939111in}{2.403562in}%
\pgfsys@useobject{currentmarker}{}%
\end{pgfscope}%
\begin{pgfscope}%
\pgfsys@transformshift{4.160479in}{2.203975in}%
\pgfsys@useobject{currentmarker}{}%
\end{pgfscope}%
\begin{pgfscope}%
\pgfsys@transformshift{4.381848in}{2.043047in}%
\pgfsys@useobject{currentmarker}{}%
\end{pgfscope}%
\begin{pgfscope}%
\pgfsys@transformshift{4.603216in}{1.807419in}%
\pgfsys@useobject{currentmarker}{}%
\end{pgfscope}%
\begin{pgfscope}%
\pgfsys@transformshift{4.824585in}{1.658632in}%
\pgfsys@useobject{currentmarker}{}%
\end{pgfscope}%
\begin{pgfscope}%
\pgfsys@transformshift{5.045953in}{1.526432in}%
\pgfsys@useobject{currentmarker}{}%
\end{pgfscope}%
\begin{pgfscope}%
\pgfsys@transformshift{5.267322in}{1.340923in}%
\pgfsys@useobject{currentmarker}{}%
\end{pgfscope}%
\begin{pgfscope}%
\pgfsys@transformshift{5.488690in}{1.208158in}%
\pgfsys@useobject{currentmarker}{}%
\end{pgfscope}%
\begin{pgfscope}%
\pgfsys@transformshift{5.710059in}{1.194737in}%
\pgfsys@useobject{currentmarker}{}%
\end{pgfscope}%
\begin{pgfscope}%
\pgfsys@transformshift{5.931427in}{0.967287in}%
\pgfsys@useobject{currentmarker}{}%
\end{pgfscope}%
\begin{pgfscope}%
\pgfsys@transformshift{6.152796in}{0.895790in}%
\pgfsys@useobject{currentmarker}{}%
\end{pgfscope}%
\begin{pgfscope}%
\pgfsys@transformshift{6.374164in}{0.694733in}%
\pgfsys@useobject{currentmarker}{}%
\end{pgfscope}%
\begin{pgfscope}%
\pgfsys@transformshift{6.595533in}{0.779250in}%
\pgfsys@useobject{currentmarker}{}%
\end{pgfscope}%
\begin{pgfscope}%
\pgfsys@transformshift{6.816901in}{0.652735in}%
\pgfsys@useobject{currentmarker}{}%
\end{pgfscope}%
\begin{pgfscope}%
\pgfsys@transformshift{7.038270in}{0.692281in}%
\pgfsys@useobject{currentmarker}{}%
\end{pgfscope}%
\end{pgfscope}%
\begin{pgfscope}%
\pgfsetrectcap%
\pgfsetroundjoin%
\pgfsetlinewidth{2.007500pt}%
\definecolor{currentstroke}{rgb}{0.494118,0.650980,0.878431}%
\pgfsetstrokecolor{currentstroke}%
\pgfsetstrokeopacity{0.600000}%
\pgfsetdash{}{0pt}%
\pgfpathmoveto{\pgfqpoint{0.066667in}{3.646107in}}%
\pgfpathlineto{\pgfqpoint{0.233333in}{3.646107in}}%
\pgfpathlineto{\pgfqpoint{0.400000in}{3.646107in}}%
\pgfusepath{stroke}%
\end{pgfscope}%
\begin{pgfscope}%
\pgfsetbuttcap%
\pgfsetbeveljoin%
\definecolor{currentfill}{rgb}{0.494118,0.650980,0.878431}%
\pgfsetfillcolor{currentfill}%
\pgfsetlinewidth{1.003750pt}%
\definecolor{currentstroke}{rgb}{0.494118,0.650980,0.878431}%
\pgfsetstrokecolor{currentstroke}%
\pgfsetdash{}{0pt}%
\pgfsys@defobject{currentmarker}{\pgfqpoint{-0.033023in}{-0.028091in}}{\pgfqpoint{0.033023in}{0.034722in}}{%
\pgfpathmoveto{\pgfqpoint{0.000000in}{0.034722in}}%
\pgfpathlineto{\pgfqpoint{-0.007796in}{0.010730in}}%
\pgfpathlineto{\pgfqpoint{-0.033023in}{0.010730in}}%
\pgfpathlineto{\pgfqpoint{-0.012614in}{-0.004098in}}%
\pgfpathlineto{\pgfqpoint{-0.020409in}{-0.028091in}}%
\pgfpathlineto{\pgfqpoint{-0.000000in}{-0.013263in}}%
\pgfpathlineto{\pgfqpoint{0.020409in}{-0.028091in}}%
\pgfpathlineto{\pgfqpoint{0.012614in}{-0.004098in}}%
\pgfpathlineto{\pgfqpoint{0.033023in}{0.010730in}}%
\pgfpathlineto{\pgfqpoint{0.007796in}{0.010730in}}%
\pgfpathlineto{\pgfqpoint{0.000000in}{0.034722in}}%
\pgfpathclose%
\pgfusepath{stroke,fill}%
}%
\begin{pgfscope}%
\pgfsys@transformshift{0.233333in}{3.646107in}%
\pgfsys@useobject{currentmarker}{}%
\end{pgfscope}%
\end{pgfscope}%
\begin{pgfscope}%
\definecolor{textcolor}{rgb}{0.000000,0.000000,0.000000}%
\pgfsetstrokecolor{textcolor}%
\pgfsetfillcolor{textcolor}%
\pgftext[x=0.533333in,y=3.587773in,left,base]{\color{textcolor}{\rmfamily\fontsize{12.000000}{14.400000}\selectfont\catcode`\^=\active\def^{\ifmmode\sp\else\^{}\fi}\catcode`\%=\active\def
\end{pgfscope}%
\begin{pgfscope}%
\pgfsetrectcap%
\pgfsetroundjoin%
\pgfsetlinewidth{2.007500pt}%
\definecolor{currentstroke}{rgb}{1.000000,0.400000,0.701961}%
\pgfsetstrokecolor{currentstroke}%
\pgfsetstrokeopacity{0.600000}%
\pgfsetdash{}{0pt}%
\pgfpathmoveto{\pgfqpoint{3.409465in}{3.646107in}}%
\pgfpathlineto{\pgfqpoint{3.576132in}{3.646107in}}%
\pgfpathlineto{\pgfqpoint{3.742798in}{3.646107in}}%
\pgfusepath{stroke}%
\end{pgfscope}%
\begin{pgfscope}%
\pgfsetbuttcap%
\pgfsetbeveljoin%
\definecolor{currentfill}{rgb}{1.000000,0.400000,0.701961}%
\pgfsetfillcolor{currentfill}%
\pgfsetlinewidth{1.003750pt}%
\definecolor{currentstroke}{rgb}{1.000000,0.400000,0.701961}%
\pgfsetstrokecolor{currentstroke}%
\pgfsetdash{}{0pt}%
\pgfsys@defobject{currentmarker}{\pgfqpoint{-0.033023in}{-0.028091in}}{\pgfqpoint{0.033023in}{0.034722in}}{%
\pgfpathmoveto{\pgfqpoint{0.000000in}{0.034722in}}%
\pgfpathlineto{\pgfqpoint{-0.007796in}{0.010730in}}%
\pgfpathlineto{\pgfqpoint{-0.033023in}{0.010730in}}%
\pgfpathlineto{\pgfqpoint{-0.012614in}{-0.004098in}}%
\pgfpathlineto{\pgfqpoint{-0.020409in}{-0.028091in}}%
\pgfpathlineto{\pgfqpoint{-0.000000in}{-0.013263in}}%
\pgfpathlineto{\pgfqpoint{0.020409in}{-0.028091in}}%
\pgfpathlineto{\pgfqpoint{0.012614in}{-0.004098in}}%
\pgfpathlineto{\pgfqpoint{0.033023in}{0.010730in}}%
\pgfpathlineto{\pgfqpoint{0.007796in}{0.010730in}}%
\pgfpathlineto{\pgfqpoint{0.000000in}{0.034722in}}%
\pgfpathclose%
\pgfusepath{stroke,fill}%
}%
\begin{pgfscope}%
\pgfsys@transformshift{3.576132in}{3.646107in}%
\pgfsys@useobject{currentmarker}{}%
\end{pgfscope}%
\end{pgfscope}%
\begin{pgfscope}%
\definecolor{textcolor}{rgb}{0.000000,0.000000,0.000000}%
\pgfsetstrokecolor{textcolor}%
\pgfsetfillcolor{textcolor}%
\pgftext[x=3.876132in,y=3.587773in,left,base]{\color{textcolor}{\rmfamily\fontsize{12.000000}{14.400000}\selectfont\catcode`\^=\active\def^{\ifmmode\sp\else\^{}\fi}\catcode`\%=\active\def
\end{pgfscope}%
\begin{pgfscope}%
\pgfsetrectcap%
\pgfsetroundjoin%
\pgfsetlinewidth{2.007500pt}%
\definecolor{currentstroke}{rgb}{0.403922,0.670588,0.623529}%
\pgfsetstrokecolor{currentstroke}%
\pgfsetstrokeopacity{0.600000}%
\pgfsetdash{}{0pt}%
\pgfpathmoveto{\pgfqpoint{6.659305in}{3.646107in}}%
\pgfpathlineto{\pgfqpoint{6.825971in}{3.646107in}}%
\pgfpathlineto{\pgfqpoint{6.992638in}{3.646107in}}%
\pgfusepath{stroke}%
\end{pgfscope}%
\begin{pgfscope}%
\pgfsetbuttcap%
\pgfsetbeveljoin%
\definecolor{currentfill}{rgb}{0.403922,0.670588,0.623529}%
\pgfsetfillcolor{currentfill}%
\pgfsetlinewidth{1.003750pt}%
\definecolor{currentstroke}{rgb}{0.403922,0.670588,0.623529}%
\pgfsetstrokecolor{currentstroke}%
\pgfsetdash{}{0pt}%
\pgfsys@defobject{currentmarker}{\pgfqpoint{-0.033023in}{-0.028091in}}{\pgfqpoint{0.033023in}{0.034722in}}{%
\pgfpathmoveto{\pgfqpoint{0.000000in}{0.034722in}}%
\pgfpathlineto{\pgfqpoint{-0.007796in}{0.010730in}}%
\pgfpathlineto{\pgfqpoint{-0.033023in}{0.010730in}}%
\pgfpathlineto{\pgfqpoint{-0.012614in}{-0.004098in}}%
\pgfpathlineto{\pgfqpoint{-0.020409in}{-0.028091in}}%
\pgfpathlineto{\pgfqpoint{-0.000000in}{-0.013263in}}%
\pgfpathlineto{\pgfqpoint{0.020409in}{-0.028091in}}%
\pgfpathlineto{\pgfqpoint{0.012614in}{-0.004098in}}%
\pgfpathlineto{\pgfqpoint{0.033023in}{0.010730in}}%
\pgfpathlineto{\pgfqpoint{0.007796in}{0.010730in}}%
\pgfpathlineto{\pgfqpoint{0.000000in}{0.034722in}}%
\pgfpathclose%
\pgfusepath{stroke,fill}%
}%
\begin{pgfscope}%
\pgfsys@transformshift{6.825971in}{3.646107in}%
\pgfsys@useobject{currentmarker}{}%
\end{pgfscope}%
\end{pgfscope}%
\begin{pgfscope}%
\definecolor{textcolor}{rgb}{0.000000,0.000000,0.000000}%
\pgfsetstrokecolor{textcolor}%
\pgfsetfillcolor{textcolor}%
\pgftext[x=7.125971in,y=3.587773in,left,base]{\color{textcolor}{\rmfamily\fontsize{12.000000}{14.400000}\selectfont\catcode`\^=\active\def^{\ifmmode\sp\else\^{}\fi}\catcode`\%=\active\def
\end{pgfscope}%
\end{pgfpicture}%
\makeatother%
\endgroup%

%% file: aaai2027.bib
@inproceedings{cmlm,
  title={Mask-predict: Parallel decoding of conditional masked language models},
  author={Ghazvininejad, Marjan and Levy, Omer and Liu, Yinhan and Zettlemoyer, Luke},
  booktitle={Proceedings of the 2019 conference on empirical methods in natural language processing and the 9th international joint conference on natural language processing (EMNLP-IJCNLP)},
  pages={6112--6121},
  year={2019}
}

@article{srr,
  title={Single-read reconstruction for DNA data storage using transformers},
  author={Nahum, Yotam and Ben-Tolila, Eyar and Anavy, Leon},
  journal={arXiv preprint arXiv:2109.05478},
  year={2021}
}

@article{dnaformer,
  title={Scalable and robust DNA-based storage via coding theory and deep learning},
  author={Bar-Lev, Daniella and Orr, Itai and Sabary, Omer and Etzion, Tuvi and Yaakobi, Eitan},
  journal={Nature Machine Intelligence},
  volume={7},
  number={4},
  pages={639--649},
  year={2025},
  publisher={Nature Publishing Group UK London}
}

@article{robuseqnet,
  title={Robust multi-read reconstruction from noisy clusters using deep neural network for DNA storage},
  author={Qin, Yun and Zhu, Fei and Xi, Bo and Song, Lifu},
  journal={Computational and Structural Biotechnology Journal},
  volume={23},
  pages={1076--1087},
  year={2024},
  publisher={Elsevier}
}

@article{dna_gan,
  title={A generative adversarial network for multiple reads reconstruction in DNA storage},
  author={Zheng, Xiaodong and Xie, Ranze and Yao, Xiangyu and Su, Yanqing and Chu, Ling and Xu, Peng and Liu, Wenbin},
  journal={Scientific Reports},
  volume={14},
  number={1},
  pages={32071},
  year={2024},
  publisher={Nature Publishing Group UK London}
}

@article{
treconlm,
title={Trace Reconstruction with Language Models},
author={Franziska Weindel and Michael Girsch and Reinhard Heckel},
journal={Transactions on Machine Learning Research},
issn={2835-8856},
year={2026},
note={}
}

@article{dnaretrace,
  title={DNA Sequence Trace Reconstruction Using Deep Learning},
  author={Cao, Ben and Xie, Lei and Liu, Zhiqiang and Li, Xue and Wang, Bin and Zhou, Shihua and Zheng, Pan and Zhang, Qiang},
  journal={bioRxiv},
  pages={2025--08},
  year={2025},
  publisher={Cold Spring Harbor Laboratory}
}

@article{latent_darm,
  title={Latent-DARM: Bridging Discrete Diffusion And Autoregressive Models For Reasoning},
  author={Berrayana, Lina and Heakl, Ahmed and Sohail, Abdullah and Hofmann, Thomas and Khan, Salman and Chen, Wei},
  journal={arXiv preprint arXiv:2603.09184},
  year={2026}
}

@article{Levenshtein1965BinaryCC,
  title={Binary codes capable of correcting deletions, insertions, and reversals},
  author={Vladimir I. Levenshtein},
  journal={Soviet physics. Doklady},
  year={1965},
  volume={10},
  pages={707-710},
  url={https://api.semanticscholar.org/CorpusID:60827152}
}

@article{edgar2004muscle,
  title={MUSCLE: multiple sequence alignment with high accuracy and high throughput},
  author={Edgar, Robert C},
  journal={Nucleic acids research},
  volume={32},
  number={5},
  pages={1792--1797},
  year={2004},
  publisher={Oxford University Press}
}

@article{antkowiak2020low,
  title={Low cost DNA data storage using photolithographic synthesis and advanced information reconstruction and error correction},
  author={Antkowiak, Philipp L and Lietard, Jory and Darestani, Mohammad Zalbagi and Somoza, Mark M and Stark, Wendelin J and Heckel, Reinhard and Grass, Robert N},
  journal={Nature communications},
  volume={11},
  number={1},
  pages={5345},
  year={2020},
  publisher={Nature Publishing Group UK London}
}

@inproceedings{srinivasavaradhan2021trellis,
  title={Trellis BMA: Coded trace reconstruction on IDS channels for DNA storage},
  author={Srinivasavaradhan, Sundara Rajan and Gopi, Sivakanth and Pfister, Henry D and Yekhanin, Sergey},
  booktitle={2021 IEEE International Symposium on Information Theory (ISIT)},
  pages={2453--2458},
  year={2021},
  organization={IEEE}
}

@inproceedings{batu2004reconstructing,
  title={Reconstructing strings from random traces},
  author={Batu, Tugkan and Kannan, Sampath and Khanna, Sanjeev and McGregor, Andrew},
  booktitle={SODA},
  volume={4},
  pages={910--918},
  year={2004}
}

@misc{gopalan2018trace,
  title={Trace reconstruction from noisy polynucleotide sequencer reads},
  author={Gopalan, Parikshit S and Yekhanin, Sergey and Ang, Siena Dumas and Jojic, Nebojsa and Racz, Miklos and Strauss, Karen and Ceze, Luis},
  year={2018},
  month=jul # "~26",
  publisher={Google Patents},
  note={US Patent App. 15/536,115}
}

@inproceedings{lin2022managing,
  title={Managing reliability skew in DNA storage},
  author={Lin, Dehui and Tabatabaee, Yasamin and Pote, Yash and Jevdjic, Djordje},
  booktitle={Proceedings of the 49th Annual International Symposium on Computer Architecture},
  pages={482--494},
  year={2022}
}

@article{organick2018random,
  title={Random access in large-scale DNA data storage},
  author={Organick, Lee and Ang, Siena Dumas and Chen, Yuan-Jyue and Lopez, Randolph and Yekhanin, Sergey and Makarychev, Konstantin and Racz, Miklos Z and Kamath, Govinda and Gopalan, Parikshit and Nguyen, Bichlien and others},
  journal={Nature biotechnology},
  volume={36},
  number={3},
  pages={242--248},
  year={2018},
  publisher={Nature Publishing Group US New York}
}

@article{sabary2024reconstruction,
  title={Reconstruction algorithms for DNA-storage systems},
  author={Sabary, Omer and Yucovich, Alexander and Shapira, Guy and Yaakobi, Eitan},
  journal={Scientific Reports},
  volume={14},
  number={1},
  pages={1951},
  year={2024},
  publisher={Nature Publishing Group UK London}
}

@article{gu2025efficient,
  title={Efficient trace reconstruction in DNA storage systems using Bidirectional Beam Search},
  author={Gu, Zhenhao and Xin, Hongyi and Sharma, Puru and Goh, Gary Yipeng and Wong, Limsoon and Nagarajan, Niranjan},
  journal={Iscience},
  volume={28},
  number={11},
  year={2025},
  publisher={Elsevier}
}

@article{song2022robust,
  title={Robust data storage in DNA by de Bruijn graph-based de novo strand assembly},
  author={Song, Lifu and Geng, Feng and Gong, Zi-Yi and Chen, Xin and Tang, Jijun and Gong, Chunye and Zhou, Libang and Xia, Rui and Han, Ming-Zhe and Xu, Jing-Yi and others},
  journal={Nature communications},
  volume={13},
  number={1},
  pages={5361},
  year={2022},
  publisher={Nature Publishing Group UK London}
}

@article{kamath2017hinge,
  title={HINGE: long-read assembly achieves optimal repeat resolution},
  author={Kamath, Govinda M and Shomorony, Ilan and Xia, Fei and Courtade, Thomas A and Tse, David N},
  journal={Genome research},
  volume={27},
  number={5},
  pages={747--756},
  year={2017},
  publisher={Cold Spring Harbor Lab}
}

@article{gantz2012digital,
  title={The digital universe in 2020: Big data, bigger digital shadows, and biggest growth in the far east},
  author={Gantz, John and Reinsel, David},
  journal={IDC iView: IDC Analyze the future},
  volume={2007},
  number={2012},
  pages={1--16},
  year={2012}
}

@article{ceze:molecular,
  title={Molecular digital data storage using DNA},
  author={Ceze, Luis and Nivala, Jeff and Strauss, Karin},
  journal={Nature Reviews Genetics},
  volume={20},
  number={8},
  pages={456--466},
  year={2019},
  publisher={Nature Publishing Group UK London}
}

@article{church:next,
  title={Next-generation digital information storage in DNA},
  author={Church, George M and Gao, Yuan and Kosuri, Sriram},
  journal={Science},
  volume={337},
  number={6102},
  pages={1628--1628},
  year={2012},
  publisher={American Association for the Advancement of Science}
}

@inproceedings{heckel:fundamental,
  author = "Reinhard Heckel and Ilan Shomorony and Kannan Ramchandran and David Tse",
  title = "Fundamental limits of {DNA} storage systems",
  year = "2017",
  booktitle = "International Symposium on Information Theory"
}

@inproceedings{sharma2024dna,
  title={DNA Storage Toolkit: A Modular End-to-End DNA Data Storage Codec and Simulator},
  author={Sharma, Puru and Yipeng, Gary Goh and Gao, Bin and Ou, Longshen and Lin, Dehui and Sharma, Deepak and Jevdjic, Djordje},
  booktitle={2024 IEEE International Symposium on Performance Analysis of Systems and Software (ISPASS)},
  pages={144--155},
  year={2024},
  organization={IEEE}
}

@article{su2024roformer,
  title={Roformer: Enhanced transformer with rotary position embedding},
  author={Su, Jianlin and Ahmed, Murtadha and Lu, Yu and Pan, Shengfeng and Bo, Wen and Liu, Yunfeng},
  journal={Neurocomputing},
  volume={568},
  pages={127063},
  year={2024},
  publisher={Elsevier}
}

@inproceedings{chandak,
  author={Chandak, Shubham and Neu, Joachim and Tatwawadi, Kedar and Mardia, Jay and Lau, Billy and Kubit, Matthew and Hulett, Reyna and Griffin, Peter and Wootters, Mary and Weissman, Tsachy and Ji, Hanlee},
  booktitle={ICASSP 2020 - 2020 IEEE International Conference on Acoustics, Speech and Signal Processing (ICASSP)}, 
  title={Overcoming High Nanopore Basecaller Error Rates for DNA Storage via Basecaller-Decoder Integration and Convolutional Codes}, 
  year={2020},
  volume={},
  number={},
  pages={8822-8826},
  doi={10.1109/ICASSP40776.2020.9053441}}

@article{diffusiongemma,
  title={How Transparent is DiffusionGemma?},
  author={Engels, Joshua and McDougall, Callum and Chughtai, Bilal and Kramar, Janos and Rajamanoharan, Senthoran and Wu, Cindy and Conmy, Arthur and Chen, Asic Q and Tarbouriech, Jean and Ma, Min and others},
  journal={arXiv preprint arXiv:2606.20560},
  year={2026}
}

@article{austin2021structured,
  title={Structured denoising diffusion models in discrete state-spaces},
  author={Austin, Jacob and Johnson, Daniel D and Ho, Jonathan and Tarlow, Daniel and Van Den Berg, Rianne},
  journal={Advances in neural information processing systems},
  volume={34},
  pages={17981--17993},
  year={2021}
}

@inproceedings{sahoo2024simple,
  title={Simple and effective masked diffusion language models},
  author={Sahoo, Subham Sekhar and Arriola, Marianne and Schiff, Yair and Gokaslan, Aaron and Marroquin, Edgar Mariano and Chiu, Justin T and Rush, Alexander M and Kuleshov, Volodymyr},
  booktitle={The Thirty-eighth Annual Conference on Neural Information Processing Systems},
  year={2024}
}
